\PassOptionsToPackage{table,dvipsnames}{xcolor}
\documentclass{muxlab}
\usepackage{amsmath,amssymb,mathtools,nicefrac}
\usepackage{algorithm}
\usepackage{algpseudocode}
\usepackage{xspace}
\newcommand{\dpc}{\ensuremath{\Delta}PC\xspace}  %
\usepackage{amsmath,amssymb}
\usepackage{wrapfig}
\usepackage[textsize=tiny]{todonotes}

\newtheorem{proposition}{Proposition}
\newtheorem{lemma}{Lemma}
\newtheorem{remark}{Remark}

\newtheorem{observation}{Observation}
\newtheorem{fix}{Fix}
\tcolorboxenvironment{observation}{muxthm}
\tcolorboxenvironment{fix}{muxthm}
\tcolorboxenvironment{assumption}{muxthm}

\definecolor{softgreen}{RGB}{239,247,239}

\newenvironment{proof}[1][Proof]{\par\noindent\textit{#1.} }{\hfill$\square$\par}

\renewcommand*{\backref}[1]{}
\renewcommand*{\backrefalt}[4]{\ifcase#1\relax\or(page #2)\else(pages #2)\fi}
\definecolor{BrandGreen}{HTML}{00754B}
\definecolor{BrandRed}{HTML}{B93430}
\definecolor{muxviolet}{HTML}{00754B}
\definecolor{muxlight}{HTML}{D7EBE2}
\definecolor{muxaccent}{HTML}{00754B}
\definecolor{muxdark}{HTML}{174A35}
\definecolor{muxrule}{HTML}{B4D4C3}
\definecolor{muxkeybox}{HTML}{F2F8F4}
\definecolor{muxlink}{HTML}{00754B}
\hypersetup{citecolor=BrandGreen,linkcolor=BrandGreen,urlcolor=BrandGreen}
\title{Scaling Predictive Coding to Large Language Models}
\renewcommand{\authorlist}{%
 {\sffamily\color{muxfg}\textbf{Matteo Forasassi}\textsuperscript{1,2},\;\;\textbf{Chang Qi}\textsuperscript{2},\;\;\textbf{Tommaso Salvatori}\textsuperscript{1,2}}%
 }
\renewcommand{\affiliationlist}{%
 {\small\textsuperscript{1}Relational Intelligence, Inc\quad\textsuperscript{2}TU Wien}\\[2pt]%
 {\small\texttt{\{Matteo,Tommaso\}@rel-int.ai}}}
\abstract{
    Predictive coding (PC) is a brain-inspired learning algorithm that approximates gradients by letting the activities of a neural network settle to a minimum of an energy, using only local computations. In deep models, however, this relaxation does not converge in practical time, making predictive coding-based transformers limited to two-layer toy models. We address this by noting that (i) the prediction error of every layer can be weighted by any positive factor without changing the update at convergence, allowing us to set these factors from how much the network amplifies the signal up to each layer, computed with local information; and (ii) heavy-ball momentum allows settling to converge with a number of steps that grows at most linearly with depth, making convergence feasible. However, in single precision, the small changes reaching early layers are still lost to rounding. To this end, we show that (iii) storing the response of each layer to the nudge separately from its activity avoids this, either by solving the linearized problem directly (TanPC) or online, without a frozen copy of the forward pass (\dpc). Both allow the use of PC to pretrain a Qwen3-0.6B language model on 1B tokens to the perplexity of backpropagation, and to train a vision transformer on ImageNet to the same accuracy: by far the largest transformer models trained with PC to date. We also study the performance under hardware non-idealities, and show that this settling also tolerates asynchronous updates, device mismatch, saturation and 3-bit weights.

\par\medskip
{\centering
  \small\sffamily
  \textcolor{BrandGreen}{%
    \textbf{Code:}\enspace
    \href{https://github.com/rel-int/ScalingPCtoLLMs}{%
      \textcolor{BrandGreen}{\nolinkurl{github.com/rel-int/ScalingPCtoLLMs}}}%
    \quad
    \ \ \ \ \
    \textbf{Demo:}\enspace
    \href{https://rel-int.github.io/ScalingPCtoLLMs/}{%
      \textcolor{BrandGreen}{\nolinkurl{rel-int.github.io/ScalingPCtoLLMs}}}%
  }%
  \par

}

}

\usepackage{placeins}
\begin{document}
\maketitle

\section{Introduction}

Deep neural networks underlie many recent advances in machine learning, from image recognition and generation \citep{vit2021dosovitskiy, diff2023peebles} to large language models, and their progress has come mostly from scale: state-of-the-art models range from billions \citep{llama2023touvron} to trillions \citep{kimi2025kimi} of parameters, and training them consumes vast computational resources. This makes energy-efficient hardware, and learning algorithms that can run on it, an important research direction. Predictive coding is one such algorithm: its learning rule is local and its inference is the relaxation of an energy, which makes it a candidate for analog and other physical hardware. Initially developed in the neurosciences as a model of learning and information processing in the brain \citep{rao1999predictive,friston2005theory}, this algorithm was later shown to approximate backpropagation when used to train neural networks \citep{approxerror2017whittington}. This approximation becomes exact in an infinitesimal inference limit, in which the equilibrium reached after the label is presented stays close to the feedforward state \citep{infinitesimal2023millidge}, and can be made arbitrarily precise using finite differences and equilibrium propagation \citep{scellier2017equilibrium,zucchet2022beyond}. %

While in practice predictive coding has been successfully used to train medium-sized
image classification models \citep{qi2026toward}, recent works reveal a persistent problem: as networks become deeper, performance degrades abruptly due to the ill-conditioning of inference \citep{mupc2025innocenti}. Consequently, performance on deep models remains poor, with no work successfully training transformers beyond two layers via relaxation \citep{salvatori2024stable,gaussian2022pinchetti}. To address this, multiple works either run the relaxation for only a small number of steps \citep{benchmarking2025pinchetti}, or avoid the relaxation altogether, performing a single backprop-like backward pass \citep{baskakovs2026closed}. This gives up, partially or totally, the advantages of the relaxation in terms of convergence and hardware suitability \citep{song2024inferring}. Why, then, is training with predictive coding so hard, if at equilibrium its update approximates backpropagation arbitrarily well?

The answer is that these results assume the equilibrium is reached, and at depth it rarely is. We study this in the case where the label enters through a small nudge of the output rather than a clamp. For small nudges, inference reduces to a linear system whose matrix depends on the network only through the Jacobians of every layer at the feedforward state, so the conditioning analysis that \citet{mupc2025innocenti} developed for deep linear networks extends to any differentiable network. We show that the condition number, which sets the number of relaxation steps, grows with the gains between layers, and hence with depth and during training. Our experiments show that on a 6-block transformer \citep{attisalluneed2017vaswani}, even 1000 relaxation steps leave the update with a cosine of at most $0.6$ with the backpropagation gradient. As most recent works run inference for far fewer than $100$ steps, the update that such models compute in practice is not the one the theory describes.

Since the condition number already exceeds $10^5$ on a 6-block transformer, running that many steps at every batch is infeasible, so we make two changes. First, we extend the observation of \citet{rosenbaum2022relationship}, who showed that the weight update does not depend on the precisions of the individual layers. Such precisions can therefore be set from the gain of the network up to that layer, computed at every training step with local messages. This puts all layers on the same scale, and bounds the condition number by the square of the depth, independently of the weights. To reduce this dependence further, we relax with heavy-ball momentum \citep{POLYAK19641}, which allows us to reach the equilibrium in a number of steps that now grows at most linearly with depth. With these two changes, $50$ relaxation steps in double precision train a 6-block transformer to the perplexity of backpropagation, with an update whose cosine with the backpropagation gradient stays above $0.98$. In single precision, however, the same method falls far short of both backpropagation and standard PC, and training very large models at scale in double precision is impractical.

The cause of this collapse is the rescaling itself: giving each layer its own scale makes early layers move orders of magnitude less than the output, so that they fall below the resolution of single precision and are rounded away. We propose two novel variations of predictive coding that address this problem: the first, TanPC, relaxes the linearised energy directly, hence using the Jacobians evaluated at the feedforward state. It is exact, but it breaks locality in time, as it stores the feedforward pass. An online variant, \dpc, evaluates every derivative at the moving state instead of the feedforward one, so that no layer keeps a frozen copy of its activity, and recovers TanPC as the nudge vanishes. In single precision, TanPC and \dpc largely outperform every other predictive coding variant we test, allowing, for the first time, the training of large-scale transformer models by relaxing an energy, rather than by a backward pass. We show this by training a 12-block vision transformer \citep{vit2021dosovitskiy} on ImageNet-1k \citep{deng2009imagenet} and pretraining a Qwen3-0.6B language model \citep{qwen3}  on 1B tokens of FineWeb-Edu \citep{fineweb2024penedo}, in both cases reaching the same performance as backpropagation in terms of top-1 accuracy and perplexity, respectively. In short, our contributions are as follows:
\begin{itemize}[leftmargin=*]
\item We show that, for small nudges, inference in any differentiable network is a linear system whose condition number grows with the layer gains. Setting the precisions from these gains bounds it by the squared depth without changing the update, and heavy-ball momentum makes the number of relaxation steps grow at most linearly with depth: in double precision, $50$ steps train a 6-block transformer to the perplexity of backpropagation.
\item We propose TanPC and \dpc, which store each layer's response to the nudge separately from its activity, so that it is not rounded away in single precision. This allows us to pretrain Qwen3-0.6B on 1B tokens (perplexity 26.49 and 26.69, against 26.38 for backpropagation) and to train a ViT-Ti/16 on ImageNet-1k: to our knowledge, by far the largest transformer models trained by relaxing an energy.
\item We show that TanPC and \dpc meet the requirements of physical hardware: they need no global clock, as the final perplexity is unchanged when layers update asynchronously with probability as low as $0.25$ per step. On a simulated analog chip combining device mismatch, saturation and 3-bit weights, learning on the chip stays within $16$ perplexity points of the ideal chip, against $62$ for physics-aware training and $182$ for a network trained with backpropagation and deployed on the chip.
\end{itemize}

\section{Background}
\label{sec:pcn}

\begin{figure}[t]
  \centering
  \includegraphics[width=\textwidth]{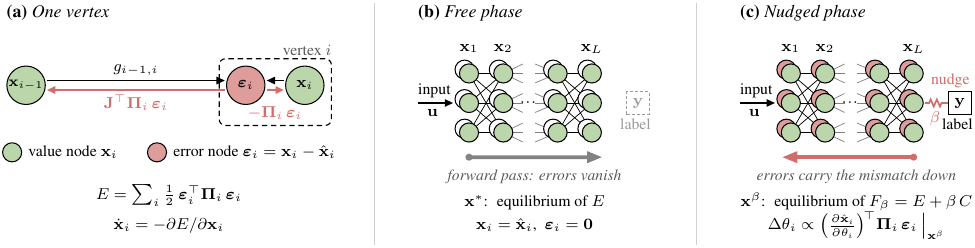}
  \vspace{-15pt}
  \caption{\textbf{Predictive coding.} (a) Each vertex holds a value node and an error node, the latter computed as the difference between value and prediction; (b) Free phase: with the input clamped, every value node matches its prediction, all errors vanish, and the network sits at its forward pass; (c) A weak spring of strength $\beta$ pulls the output towards the label; the errors it creates travel down the network, and each weight is updated from the error of its own vertex.}
  \vspace{-5pt}
  \label{fig:pc_background}
\end{figure}

A predictive coding network (PCN) is a chain of $L$ vertices, in which each vertex $i$ carries a value node
$\mathbf{x}_i$, a prediction $\hat{\mathbf{x}}_i = g_{i-1,i}(\mathbf{x}_{i-1})$ of that value node from the vertex below,
computed by a parametric map $g_{i-1,i}$ with parameters $\theta_i$, the resulting error node
$\boldsymbol{\varepsilon}_i = \mathbf{x}_i - \hat{\mathbf{x}}_i$, and a precision $\boldsymbol{\Pi}_i$ that weights the
error. Collecting all value nodes into $\mathbf{x}$ and all parameters into $\theta$, the network is described by the
energy on the left-hand side of \eqref{eq:energy}, and its value nodes descend it as on the right-hand side,
\begin{equation}
  E(\theta, \mathbf{x}) = \sum_{i=1}^{L} \tfrac{1}{2}\, \boldsymbol{\varepsilon}_i^{\top} \boldsymbol{\Pi}_i\, \boldsymbol{\varepsilon}_i ,
  \qquad
  \dot{\mathbf{x}}_i = -\frac{\partial E}{\partial \mathbf{x}_i}
           = -\boldsymbol{\Pi}_i \boldsymbol{\varepsilon}_i
             + \mathbf{J}_{g_{i,i+1}}(\mathbf{x}_i)^{\top} \boldsymbol{\Pi}_{i+1} \boldsymbol{\varepsilon}_{i+1},
  \label{eq:energy}
\end{equation}
where $\mathbf{J}_g$ denotes the Jacobian of $g$. Each value node is pulled towards its own prediction and, through
$\mathbf{J}_{g_{i,i+1}}^{\top}$, by the error it causes in the vertex above (the second term is absent for $i = L$).

\paragraph{Inference.}
Given a sample $(\mathbf{u}, \mathbf{y})$, the weights are fixed and the free value nodes relax under \eqref{eq:energy}. In the free phase, the input vertex is clamped, $\mathbf{x}_0 = \mathbf{u}$, and every value node is
set to its incoming prediction, $\mathbf{x}_i = \hat{\mathbf{x}}_i$: all errors vanish, and the resulting \emph{free
equilibrium} $\mathbf{x}^{*}$ is the forward pass of the underlying network \citep{approxerror2017whittington}. In
standard PC, the value node of the output vertex $\mathcal{O} = \{L\}$ is then clamped to the label,
$\mathbf{x}_{\mathcal{O}} = \mathbf{y}$. In this work, we follow instead \citet{pcep2026kerjan}, who apply equilibrium
propagation (EP) \citep{scellier2017equilibrium} to the PC energy \eqref{eq:energy}, which we call PC-EP: the clamp
is replaced with a \emph{nudge}.

\paragraph{Learning.}
Once the free equilibrium $\mathbf{x}^{*}$ is reached, the label enters through a cost $C$ on the output vertex,
weighted by a small constant $\beta > 0$,
\begin{equation}
  F_\beta(\theta, \mathbf{x}, \mathbf{y}) = E(\theta, \mathbf{x}) + \beta\, C(\mathbf{x}_{\mathcal{O}}, \mathbf{y}),
  \label{eq:nudged-energy}
\end{equation}
and all value nodes, output included, relax on $F_\beta$ from $\mathbf{x}^{*}$ to the \emph{nudged equilibrium}
$\mathbf{x}^{\beta}$, at which the errors carry the mismatch with the label down the hierarchy. Since $C$ does not
depend on $\theta$, the weight update contrasts the two equilibria of $E$,
\begin{equation}
  G_{\mathrm{EP}}(\beta) = \frac{1}{\beta}\Big( \frac{\partial E}{\partial \theta}(\theta, \mathbf{x}^{\beta})
                        - \frac{\partial E}{\partial \theta}(\theta, \mathbf{x}^{*}) \Big)
  \;\xrightarrow{\;\beta \to 0\;}\; \nabla_\theta \mathcal{L}(\theta),
  \qquad \mathcal{L}(\theta) = C\big(\mathbf{x}^{*}_{\mathcal{O}}(\theta), \mathbf{y}\big),
  \label{eq:ep-update}
\end{equation}
and the parameters are updated as $\theta \leftarrow \theta - \eta\, G_{\mathrm{EP}}(\beta)$, with learning rate $\eta$:
$\nabla_\theta \mathcal{L}$ is the backpropagation gradient of the cost. Because the errors vanish at the free
equilibrium, the second term of \eqref{eq:ep-update} is zero: with the value nodes held at $\mathbf{x}^{\beta}$, the
weights take a step of gradient descent on the energy, scaled by $1/\beta$,
\begin{equation}
  \Delta\theta_i = -\frac{\eta}{\beta}\, \nabla_{\theta_i} E(\theta, \mathbf{x}^{\beta})
                 = \frac{\eta}{\beta}\Big(\frac{\partial \hat{\mathbf{x}}_i}{\partial \theta_i}\Big)^{\!\top} \boldsymbol{\Pi}_i\, \boldsymbol{\varepsilon}_i \,\Big|_{\mathbf{x} = \mathbf{x}^{\beta}} .
  \label{eq:weight-update}
\end{equation}
Since $\theta_i$ enters the energy only through the prediction $\hat{\mathbf{x}}_i$, this gradient is the product of the
precision-weighted error of vertex $i$ and the sensitivity of its prediction to its own weights. Both the relaxation
\eqref{eq:energy} and the update \eqref{eq:weight-update} use only quantities of a vertex and its neighbours.

\paragraph{Relation to backpropagation.}
At the nudged equilibrium, the errors carry the backpropagated errors. For the cost $C$, backpropagation assigns to each
vertex the error $\boldsymbol{\delta}_i$, computed as
$\boldsymbol{\delta}_L = \nabla_{\mathbf{x}_L} C$ and $\boldsymbol{\delta}_i = \mathbf{J}_{g_{i,i+1}}^{\top}
\boldsymbol{\delta}_{i+1}$. Relaxing the energy to zero gives the same recursion for the precision-weighted
errors, $\boldsymbol{\Pi}_i \boldsymbol{\varepsilon}_i = \mathbf{J}_{g_{i,i+1}}^{\top} \boldsymbol{\Pi}_{i+1}
\boldsymbol{\varepsilon}_{i+1}$, with the Jacobians evaluated at $\mathbf{x}^{\beta}$ instead of the forward pass. When
the nudge is small, the two coincide up to a factor $-\beta$, and \eqref{eq:weight-update} approximates the
backpropagation gradient \citep{approxerror2017whittington}; the correspondence holds on arbitrary computation graphs
\citep{millidge2022arbitrary} and becomes exact in the limit of an infinitesimal nudge \citep{infinitesimal2023millidge}.
The one-sided estimator \eqref{eq:ep-update} has a bias of order $\beta$; contrasting the equilibria
at $+\beta$ and $-\beta$ instead reduces it to order $\beta^{2}$ \citep{laborieux2021scaling}.

\paragraph{Speed of relaxation.}
How fast the relaxation reaches the nudged equilibrium is set, near the equilibrium, by the Hessian of the energy in the
value nodes and by its condition number,
\begin{equation}
  \mathbf{H} = \nabla_{\mathbf{x}}^2 E, \qquad \kappa(\mathbf{H}) = \frac{\lambda_{\max}(\mathbf{H})}{\lambda_{\min}(\mathbf{H})} .
  \label{eq:hessian}
\end{equation}
On a quadratic, gradient descent with step $1/\lambda_{\max}$ contracts the distance to the minimiser by a factor $(1 - 1/\kappa)$ per step, so reaching a relative accuracy $\tau$ takes $T \approx \kappa \ln(1/\tau)$ steps. In deep linear networks, the PC energy is exactly quadratic in the value nodes, and \citet{mupc2025innocenti} show that $\kappa$ grows with depth and during training, progressively slowing inference.

\section{Methods}
\label{sec:methods}

\begin{figure}[t]
    \centering
    \includegraphics[width=1\linewidth]{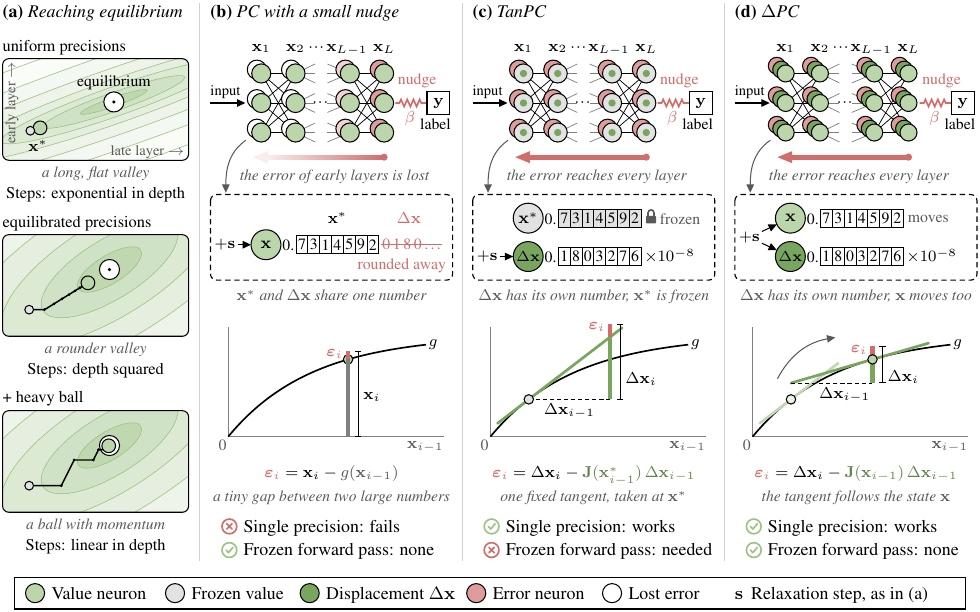}
    \caption{\textbf{Reaching the equilibrium, and keeping it in single precision.}
(a)~With uniform precisions, the energy landscape is long and flat, slowing descent. Equilibrated precisions make it rounder, and heavy-ball momentum further accelerates convergence.
(b--d)~With the resulting step $\mathbf{s}$, a small output nudge displaces every layer, but the signal struggles to reach early ones.
(b)~PC stores the state and displacement together: in early layers, rounding erases the displacement and hence the error (red);
(c)~TanPC freezes the forward pass (gray) and stores $\Delta\mathbf{x}$ separately (dark green). The error reaches every layer, yielding the exact backpropagation gradient, but requiring storage of the forward pass;
(d)~\dpc also stores the displacement separately, but lets the state (light green) evolve. Nothing is frozen, at the cost of a small bias that vanishes with the nudge.
Step counts are worst-case; digits and displacements are illustrative.}
    \label{fig:method}
    \vspace{-5pt}
\end{figure}

We now analyse why PC-EP fails to reach its equilibrium in deep networks, and derive from this analysis a principled
fix for each obstacle. We show that for small nudges, inference is a linear system whose condition number grows with the gains of
the layers (Observation~\ref{obs:linear}). Since the precisions do not change the weight update at equilibrium
(Observation~\ref{obs:precisions}), they can be chosen to bound the condition number by the squared depth
(Fix~\ref{fix:precisions}), and heavy-ball momentum then makes the number of relaxation steps linear in depth
(Fix~\ref{fix:heavy-ball}). In single precision one obstacle remains: the small displacements caused by the nudge are
rounded away (Observation~\ref{obs:fp32}). TanPC and \dpc remove it by storing the displacement as a separate
variable (Fixes~\ref{fix:tangent} and~\ref{fix:live}). We illustrate each step using a stack of $6$
transformer blocks with three vertices each (Figure~\ref{fig:block}, Appendix~\ref{app:reference}).
\begin{figure}[t]
    \centering
    \includegraphics[width=1\linewidth]{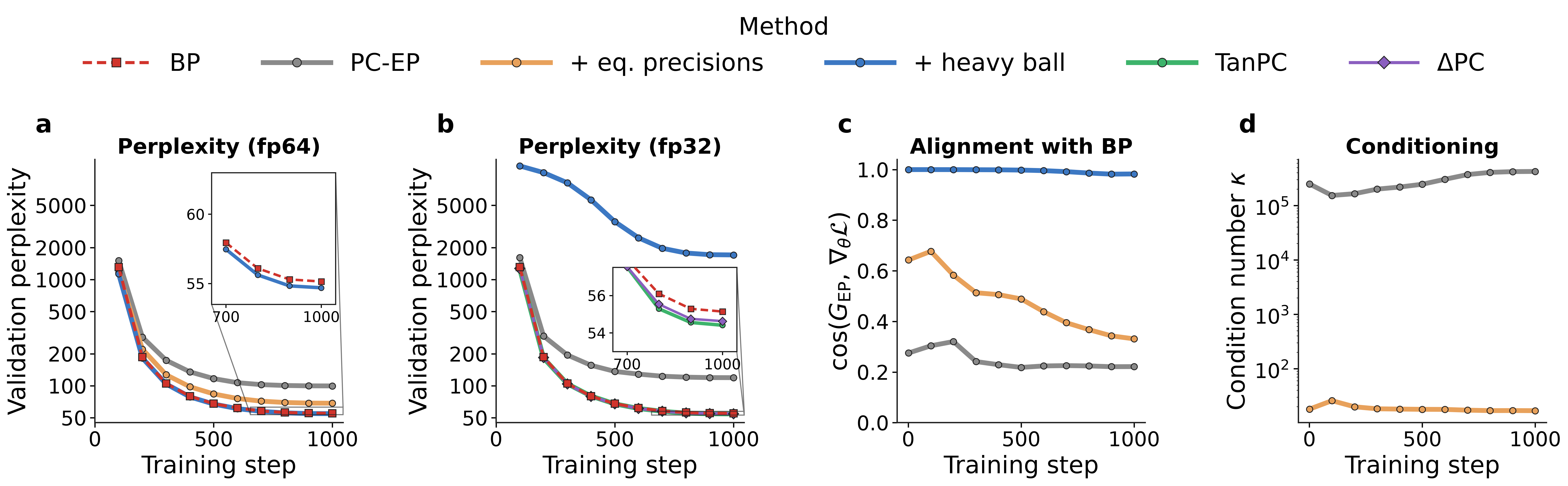}
    \caption{PC-EP on the 6-block transformer, with 50 relaxation steps per update for 1000 training steps, in fp64
    (a, c, d) and fp32 (b). (a, b)~Validation perplexity. (c)~Cosine between the
    PC-EP update and the backpropagation gradient. (d)~Condition number of the Hessian with uniform and
    equilibrated precisions; heavy ball, TanPC and \dpc use the same equilibrated precisions. In fp32, only TanPC and \dpc match backpropagation.}
    \label{fig:ablations}
    \vspace{-5pt}
\end{figure}

\begin{observation} \label{obs:linear}
\textit{For small nudges, inference is a linear system whose condition number grows with the layer gains.}
\end{observation}

We write the nudged state as the free equilibrium plus a displacement,
$\mathbf{x} = \mathbf{x}^{*} + \Delta\mathbf{x}$, and expand the nudged energy \eqref{eq:nudged-energy} around
$\mathbf{x}^{*}$. For every parent $j$ of vertex $i$, let $\mathbf{J}_{ij}(\mathbf{x}_j) \coloneqq
\mathbf{J}_{g_{j,i}}(\mathbf{x}_j)$ be the Jacobian of the prediction along the edge, and $\mathbf{J}_{ij} =
\mathbf{J}_{ij}(\mathbf{x}^{*}_j)$ its value at the free equilibrium; $\mathbf{J}$ is the matrix with blocks $\mathbf{J}_{ij}$, and $\mathbf{D} = \mathbf{I} - \mathbf{J}$. Since every error vanishes at
$\mathbf{x}^{*}$, to first order in the displacement the errors are $\boldsymbol{\varepsilon} = \mathbf{D}\,\Delta\mathbf{x}$,
and the nudged energy is, up to a constant, the quadratic
\begin{equation}
  Q_\beta(\Delta\mathbf{x}) = \tfrac{1}{2}\, \Delta\mathbf{x}^{\top} \mathbf{H}\, \Delta\mathbf{x} + \beta\, \nabla_{\mathbf{x}} C \cdot \Delta\mathbf{x} ,
  \qquad \mathbf{H} = \mathbf{D}^{\top} \boldsymbol{\Pi}\, \mathbf{D} .
  \label{eq:quadratic}
\end{equation}
The terms it neglects, from the curvature of the predictions and of the cost, are
$O(\|\Delta\mathbf{x}\|^{3}) + O(\beta\|\Delta\mathbf{x}\|^{2})$ (Appendix~\ref{app:tangent}), with $\Delta\mathbf{x}$ itself $O(\beta)$. Its minimiser $\Delta\bar{\mathbf{x}}$ solves the linear system
\begin{equation}
  \mathbf{H}\, \Delta\bar{\mathbf{x}} = -\beta\, \nabla_{\mathbf{x}} C ,
  \label{eq:linear-system}
\end{equation}
and agrees with the exact nudged displacement up to $O(\beta^{2})$ (Appendix~\ref{app:tangent}): for small nudges,
the relaxation is an iterative solver for \eqref{eq:linear-system}, and the non-linearities of the network enter only
through the Jacobians in $\mathbf{D}$.

How fast the relaxation reaches this minimiser is set by the condition number of $\mathbf{H}$. Ordering the vertices
from input to output makes $\mathbf{J}$ strictly block-lower-triangular, so $\mathbf{D}$ has identity blocks on its
diagonal and is invertible, and $\mathbf{H}$ is positive definite: the inference landscape is a strictly convex
quadratic with a single minimum, and gradient descent needs about $\kappa \ln(1/\tau)$ steps to
reach it. Hence, the condition number
governs the convergence of the nudged phase for small $\beta$. On the reference model with uniform precisions,
$\kappa$ already exceeds $10^{5}$ and grows during training (Figure~\ref{fig:ablations}d), and with 50 relaxation steps
the update keeps a cosine of at most $0.32$ with the backpropagation gradient, with a final perplexity of $99.8$
against $55.1$ for backpropagation (Figure~\ref{fig:ablations}a,c); more relaxation steps narrow the gap but do not close it
(Appendix~\ref{app:figures}).

\begin{observation} \label{obs:precisions}
\textit{At the nudged equilibrium, the precision-weighted errors are the backpropagated errors scaled by $\beta$, for
any choice of the precisions.}
\end{observation}

For small nudges this correspondence (Section~\ref{sec:pcn}) is exact to first order in $\beta$, and it holds for any
choice of the precisions. Substituting $\mathbf{H} = \mathbf{D}^{\top} \boldsymbol{\Pi} \mathbf{D}$ into
\eqref{eq:linear-system} and writing $\bar{\boldsymbol{\varepsilon}} = \mathbf{D} \Delta\bar{\mathbf{x}}$ for the
errors at its minimiser gives
\begin{equation}
  \mathbf{D}^{\top} \big( \boldsymbol{\Pi} \bar{\boldsymbol{\varepsilon}} \big) = -\beta\, \nabla_{\mathbf{x}} C
  \quad\Longrightarrow\quad
  \boldsymbol{\Pi}_i\, \bar{\boldsymbol{\varepsilon}}_i = -\beta\, \boldsymbol{\delta}_i .
  \label{eq:errors-are-adjoints}
\end{equation}
Since $\mathbf{D}$ is invertible, the first equation fixes the weighted errors $\boldsymbol{\Pi} \bar{\boldsymbol{\varepsilon}}$
from the Jacobians and the cost alone, whatever $\boldsymbol{\Pi}$ is; row by row, it is the backpropagation recursion
of Section~\ref{sec:pcn} (Lemma~\ref{lem:adjoint}), which gives the second equation in \eqref{eq:errors-are-adjoints}.
The precisions change $\bar{\boldsymbol{\varepsilon}}$ and $\Delta\bar{\mathbf{x}}$, but not the weighted errors that the
weight update \eqref{eq:weight-update} reads.

\begin{fix} \label{fix:precisions}
\textit{Equilibrated precisions bound the condition number by the squared depth.}
\end{fix}

With uniform precisions, $\kappa$ is bounded below by the square of the largest forward sensitivity between two
vertices,
\begin{equation}
  \kappa \;\ge\; \max_{i > j} \Big\| \frac{\partial \mathbf{x}_i}{\partial \mathbf{x}_j} \Big\|^{2} ,
  \label{eq:kappa-gain-bound}
\end{equation}
and each sensitivity is a sum, over the paths between the two vertices, of products of Jacobians, which compound with depth  (Lemma~\ref{lem:spectral-bounds}, Appendix~\ref{app:conditioning}). This growth comes from measuring all vertices on the same scale, although the network amplifies displacements by the
gains in between, and Observation~\ref{obs:precisions} leaves the precisions free to correct it. At every update we can have each vertex
measure the gain $\|\mathbf{J}_{ij}\|$ of its incoming edges at the free equilibrium with a few iterations of power iteration or Lanczos
(Appendix~\ref{app:equilibration-dag}). Starting from $\sigma_0 = 1$ at the input, each vertex then computes its scale
from those of its parents, and its precision from its scale,
\begin{equation}
  \sigma_i \;=\; \sum_{j \in \mathrm{pa}(i)} \|\mathbf{J}_{ij}\|\, \sigma_j ,
  \qquad
  \boldsymbol{\Pi}_i = \sigma_i^{-2}\mathbf{I} .
  \label{eq:scales}
\end{equation}
The scale is thus the cumulative gain from
the input, summed over paths; we then divide every scale by $\sigma_L$, so that $\sigma_L = 1$ at the output, which
does not change the spectrum (Appendix~\ref{app:equilibration-dag}). The scales are held fixed during the relaxation. The relaxation runs in the rescaled
coordinates $\mathbf{v}_i = \Delta\mathbf{x}_i / \sigma_i$, that is, with a step size proportional to $\sigma_i^{2}$ at
vertex $i$, and in these coordinates each rescaled error $\boldsymbol{\Pi}_i^{1/2}\boldsymbol{\varepsilon}_i$ reads
\begin{equation}
  \frac{\boldsymbol{\varepsilon}_i}{\sigma_i} \;=\; \mathbf{v}_i \;-\; \sum_{j \in \mathrm{pa}(i)} \frac{\sigma_j}{\sigma_i}\, \mathbf{J}_{ij}\, \mathbf{v}_j ,
  \label{eq:equilibrated-precisions}
\end{equation}
so every edge has a gain of at most one. Whatever the weights, if no gain is underestimated, the condition number is bounded by the depth and
by the largest number of children of a vertex (Proposition~\ref{prop:equilibration},
Appendix~\ref{app:conditioning}):
\begin{equation}
  \lambda_{\max} \le (1 + \sqrt{c})^{2}, \qquad \lambda_{\min} \ge L^{-2}, \qquad \kappa \le (1+\sqrt{c})^{2} L^{2},
  \label{eq:kappa-bound}
\end{equation}
where $c$ is the largest number of children of a vertex ($c = 1$ for a feed-forward stack, $\lambda_{\max} \le 4$;
$c = 2$ with residual connections, $\lambda_{\max} \le (1+\sqrt{2})^{2} \approx 5.8$). Unlike \eqref{eq:kappa-gain-bound},
this bound does not grow with the gains of the layers and it grows only
quadratically with depth. On the reference model, equilibration brings $\kappa$ to
about $20$ throughout training (Figure~\ref{fig:ablations}d); with the same 50 steps of gradient descent, the cosine rises
to between $0.33$ and $0.68$ and the final perplexity improves to $68.6$ (Figure~\ref{fig:ablations}a,c).
\begin{fix} \label{fix:heavy-ball}
\textit{Heavy ball on the known spectral band makes the number of relaxation steps linear in depth.}
\end{fix}
With equilibrated precisions, gradient descent still needs a number of steps proportional to $\kappa$, that is, of order $L^{2}$. Momentum reduces this dependence from $\kappa$ to
$\sqrt{\kappa}$, provided that its constants are set from the extreme eigenvalues of the Hessian
\citep{POLYAK19641}. Without equilibration these are unknown and change during training; with it, they
are bounded by \eqref{eq:kappa-bound}, and we can use $\lambda_{\min} = L^{-2}$ and
$\lambda_{\max} = (1+\sqrt{c})^{2}$. Since in practice $\lambda_{\min}$ stays far above this worst case, on the reference
model we use the band $[0.1, 8]$, which contains the spectrum with a margin at both ends (Appendix~\ref{app:depth}). We relax with
heavy-ball momentum in the rescaled coordinates,
\begin{equation}
  \mathbf{v}_{t+1} = \mathbf{v}_t + \mu\, (\mathbf{v}_t - \mathbf{v}_{t-1}) - \alpha\, \nabla_{\mathbf{v}} Q_\beta(\mathbf{v}_t),
  \qquad
  \alpha = \frac{4}{\big(\sqrt{\lambda_{\max}} + \sqrt{\lambda_{\min}}\big)^{2}}, \quad
  \mu = \Big( \frac{\sqrt{\kappa} - 1}{\sqrt{\kappa} + 1} \Big)^{2}.
  \label{eq:polyak}
\end{equation}
With a fixed band, both constants depend only on the depth and on the graph, not on the weights, so choosing them with
\eqref{eq:polyak} ensures convergence throughout training. To leading order, the number of
steps to reach a relative accuracy $\tau$ becomes (Appendix~\ref{app:rates}, where we give a strict bound)
\begin{equation}
  T \;\approx\; \tfrac{1}{2}\sqrt{\kappa}\,\ln(1/\tau) \;\le\; \tfrac{1+\sqrt{c}}{2}\, L \ln(1/\tau),
  \label{eq:ticks-heavy-ball}
\end{equation}
linear in the depth instead of quadratic, up to a logarithmic factor in the strict bound. In practice the number of steps grows even more slowly with depth, since
the spectrum is far from the worst case of \eqref{eq:kappa-bound} (Appendix~\ref{app:depth}). With the same 50 steps,
heavy ball reaches the equilibrium: the cosine with the backpropagation gradient stays above $0.98$, and the
reference model trains to the perplexity of backpropagation in double precision ($54.7$ against $55.1$;
Figure~\ref{fig:ablations}a,c; Figure~\ref{fig:method}a shows both fixes on the energy landscape).

\begin{observation} \label{obs:fp32}
\textit{In single precision, the nudged state cannot be stored next to the free state.}
\end{observation}
The analysis so far assumes exact arithmetic. Equilibration, however, conditions the spectrum by giving
each vertex its own scale, and the price is paid in dynamic range. Since $\mathbf{v}$ is balanced by construction,
the displacement of vertex $i$ is $\Delta\mathbf{x}_i = \sigma_i \mathbf{v}_i$, so its response to the nudge is
proportional to $\sigma_i$. With $\sigma_L = 1$ at the output, the scales decrease towards the input by the gain of each
edge, and the early vertices respond to the nudge by orders of magnitude less than the output. When the nudged state is
stored as $\mathbf{x}^{*} + \Delta\mathbf{x}$, any displacement below the resolution of the mantissa relative to the free
state, about $6 \cdot 10^{-8}\,\|\mathbf{x}^{*}_i\|$ in single precision, is rounded away (Figure~\ref{fig:method}b). The rounding error is then
larger than the error $\bar{\boldsymbol{\varepsilon}}_i$ it perturbs, and since $\boldsymbol{\Pi}_i$ scales both alike
in the weight update \eqref{eq:weight-update}, the backpropagated error of the early vertices is replaced by noise (Appendix~\ref{app:dynamic-range}).

\begin{fix} \label{fix:tangent}
\textit{Relaxing the linearised energy (TanPC) keeps inference exact and unbiased in single precision.}
\end{fix}

A possible solution consists in computing directly the limit of the update \eqref{eq:ep-update} as $\beta \to 0$,
which only requires the displacement $\Delta\mathbf{x}$ and never the nudged state itself. This can be done by
relaxing the quadratic \eqref{eq:quadratic} in the displacements, with the Jacobians held at the free state: each
vertex stores its displacement $\Delta\mathbf{x}_i$ as its own variable, separate from its activity (Figure~\ref{fig:method}c), and computes its
error from the displacements of its parents,
\begin{equation}
  \boldsymbol{\varepsilon}_i \;=\; \Delta\mathbf{x}_i \;-\; \sum_{j \in \mathrm{pa}(i)} \mathbf{J}_{ij}(\mathbf{x}^{*}_j)\, \Delta\mathbf{x}_j ,
  \label{eq:tan-errors}
\end{equation}
so that $\boldsymbol{\varepsilon} = \mathbf{D}\Delta\mathbf{x}$ exactly. We call this method Tangent PC (TanPC), as it performs inference directly on the
linearised model of the network; the full algorithm is given in Appendix~\ref{app:algorithm}
(Algorithm~\ref{alg:tanpc}). This has two consequences. First, the minimiser solves \eqref{eq:linear-system} exactly, for any $\beta$: the terms
that \eqref{eq:quadratic} neglects are absent rather than approximated, $\Delta\mathbf{x}$ is linear in $\beta$, and
$\beta$ cancels in the weight update, which is therefore the backpropagation gradient with no bias and no second
phase. Second, no displacement is ever added to the free state: each vertex stores its displacement on its own, in the
rescaled coordinates $\mathbf{v}_i = \Delta\mathbf{x}_i/\sigma_i$ of Fix~\ref{fix:precisions}, which are balanced across
vertices, so nothing is rounded away in single precision. In single precision, TanPC trains the reference model to the
perplexity of backpropagation (Figure~\ref{fig:ablations}b).

\begin{fix} \label{fix:live}
\textit{Evaluating every derivative at the live state (\dpc) gives an online counterpart of TanPC that holds no
frozen feedforward state.}
\end{fix}

TanPC is local in space but not entirely in time: derivatives are evaluated at the free state, requiring each vertex to retain its feedforward value $\mathbf{x}^{*}_i$ throughout relaxation. This is undesirable for physical hardware, where local derivatives are available at the current rather than a past state. \dpc removes this requirement by evaluating derivatives at the current state. Each vertex holds its value $\mathbf{x}_i$, initialized at $\mathbf{x}^{*}_i$, and its displacement $\Delta\mathbf{x}_i$, initialized at zero. Each relaxation step is added to both (Figure~\ref{fig:method}d), tracking the displacement without storing the reference state. Computing the error as $\mathbf{x}_i - \hat{\mathbf{x}}_i$ subtracts two activation-scale quantities, reintroducing the rounding errors of Observation~\ref{obs:fp32}. Since errors vanish at free equilibrium, the error is exactly $\Delta\mathbf{x}_i - \sum_{j} [\, g_{j,i}(\mathbf{x}_j) - g_{j,i}(\mathbf{x}_j - \Delta\mathbf{x}_j) \,]$, but each bracket still involves such a subtraction. \dpc retains only the first-order term, computed from the displacements, with an approximation error of $O(\beta^{2})$.
\begin{equation}
  \boldsymbol{\varepsilon}_i \;=\; \Delta\mathbf{x}_i \;-\; \sum_{j \in \mathrm{pa}(i)} \mathbf{J}_{ij}(\mathbf{x}_j)\, \Delta\mathbf{x}_j ,
  \label{eq:live-errors}
\end{equation}

These are the errors \eqref{eq:tan-errors} of TanPC, with each Jacobian taken at the live state of the parent instead of the free state; the
gradient of the cost and the sensitivities $\partial\hat{\mathbf{x}}_i/\partial\theta_i$ of the weight update are also
taken at the live state (Algorithm~\ref{alg:livepc}). The relaxation is therefore descent on the nudged energy
\eqref{eq:nudged-energy} up to $O(\beta^{2})$, the analysis of Fixes~\ref{fix:precisions} and~\ref{fix:heavy-ball}
carries over, and the weight update is the PC-EP update, which matches the backpropagation gradient up to the $O(\beta)$
bias of the EP estimator. As $\beta \to 0$ the live state stays at the free state, and \dpc becomes TanPC. Since every
term of \eqref{eq:live-errors} is proportional to a displacement, \dpc loses nothing to rounding in single precision,
for the same reason as TanPC, and the only memory it adds to the vertex is the displacement, a running sum of its own
updates. In single precision it matches backpropagation as well ($54.6$; Figure~\ref{fig:ablations}b).

\section{Experiments}
\label{sec:experiments}

We test TanPC and \dpc at large scale by pretraining a Qwen3-0.6B language model on 1B tokens of FineWeb-Edu
\citep{fineweb2024penedo} and training a vision transformer on ImageNet-1k \citep{deng2009imagenet}. We
ask three questions: whether the trained model reaches the backpropagation performance, whether the update stays
aligned with the backpropagation gradient throughout training, and whether the number of relaxation steps stays bounded.
Every run uses single precision and is compared with a \emph{backpropagation twin}: the same network trained with backpropagation. Each block carries three vertices (Appendix~\ref{app:block}).
Implementation details and design choices are given in Appendices~\ref{app:qwen} and~\ref{app:vit}.

\subsection{Qwen3-0.6B on FineWeb-Edu}
\label{sec:qwen}
\paragraph{Setup.} We pretrain the Qwen3-0.6B architecture \citep{qwen3}, with 28 blocks of width 1024,
grouped-query attention with 16 query and 8 key-value heads, rotary
embeddings and tied embeddings (596M parameters), for $L = 84$ vertices. We train on 1B tokens of FineWeb-Edu with a context of 512 tokens and a batch of 192 sequences (98k tokens
per step), for 10{,}173 steps. All settings are listed in Appendix~\ref{app:qwen}.

\begin{table}[t]
  \centering
  \caption{Validation perplexity of Qwen3-0.6B on FineWeb-Edu and top-1 accuracy (\%) of ViT-Ti/16 on ImageNet-1k
  along training, for \dpc, TanPC and the backpropagation twin (BP). In brackets, the mean number of relaxation steps
  per update, over the last 250 updates (Qwen3-0.6B) or the epoch (ViT).}
  \label{tab:scaling}
  \small
  \setlength{\tabcolsep}{4pt}
  \setlength{\aboverulesep}{0pt}\setlength{\belowrulesep}{0pt}
  \renewcommand{\arraystretch}{1.25}
  \begin{tabular}{lccc|lccc}
    \toprule
    \multicolumn{4}{c|}{Qwen3-0.6B: perplexity} & \multicolumn{4}{c}{ViT-Ti/16: top-1 accuracy (\%)} \\
    \cmidrule{1-4} \cmidrule{5-8}
    Tokens & \dpc & TanPC & BP & Epoch & \dpc & TanPC & BP \\
    \midrule
    49M   & 57.13 (92) & 57.28 (91) & 56.92 & 1   & 6.47 (65)  & 6.69 (65)  & 6.47 \\
    98M   & 43.04 (85) & 43.13 (85) & 43.60 & 10  & 28.66 (44) & 30.61 (44) & 29.61 \\
    246M  & 35.13 (86) & 34.86 (84) & 34.95 & 25  & 34.03 (47) & 33.89 (44) & 33.92 \\
    492M  & 30.85 (85) & 30.92 (86) & 30.91 & 50  & 42.89 (46) & 42.55 (45) & 43.19 \\
    737M  & 28.25 (88) & 28.66 (89) & 28.72 & 75  & 54.72 (48) & 55.15 (48) & 54.94 \\
    1.00B & 26.69 (89) & 26.49 (91) & 26.38 & 100 & 62.64 (49) & 62.71 (48) & 62.48 \\
    \bottomrule
  \end{tabular}
\end{table}
\vspace{-5pt}

\paragraph{Results.} After 1B tokens, \dpc and TanPC reach validation perplexities of $26.69$ and $26.49$, respectively, compared to $26.38$ for the backpropagation twin (Table~\ref{tab:scaling}). Both updates are indistinguishable in direction from the backpropagation gradient throughout training, as measured by cosine similarity on a held-out batch (Figure~\ref{fig:qwen-curves}b). After the first few hundred training steps, relaxation requires 84--92 steps on average (Table~\ref{tab:scaling}), remaining bounded throughout training. GPU computational costs are discussed in Appendix~\ref{app:cost}.

\subsection{ViT on ImageNet}
\paragraph{Setup.} To evaluate the methods on image classification, we train a ViT-Ti/16 \citep{vit2021dosovitskiy}
(12 blocks of width 192, 5.7M parameters, $L = 36$ vertices) on ImageNet-1k \citep{deng2009imagenet} for 100 epochs,
with a batch of 516 images and a standard augmentation recipe. To limit the cost of training, images are cropped to
$112 \times 112$ pixels. All settings are listed in Appendix~\ref{app:vit}.

\paragraph{Results.} TanPC ends at $62.71\%$ top-1 accuracy and \dpc at $62.64\%$, against $62.48\%$ for the backpropagation twin. The difference in top-1
accuracy to the twin stays between $-0.8$ and $+1.1$ points for TanPC and between $-1.3$ and $+1.4$ for \dpc
(Figure~\ref{fig:vit-curves}a). Both forms need between 44 and 49 relaxation steps on average from the second epoch on
(Table~\ref{tab:scaling}). Their update stays aligned with the backpropagation gradient, with a median cosine of $0.9999$ over training (Figure~\ref{fig:vit-curves}b); late in training a few batches have a lower cosine, which brings the epoch mean down to $0.90$ for \dpc and $0.94$ for TanPC. Both methods train a vision
transformer to the accuracy of backpropagation, with a bounded number of relaxation steps.

\section{Towards deployment on physical hardware}
\label{sec:hardware}

TanPC and \dpc train transformer models with predictive coding, but to be deployable on physical hardware they must
also suit the local and asynchronous nature of physical devices, in which each vertex relaxes as an independent unit, and be robust to the non-idealities of
analog hardware, such as device mismatch, saturation and weights stored with only a few bits. We test these properties
on the reference model (Appendix~\ref{app:hardware}).

\subsection{Asynchronous updates and local stopping}

\begin{figure}[t]
  \centering
  \begin{minipage}[t]{0.58\linewidth}
    \vspace{0pt}
    \includegraphics[width=\linewidth]{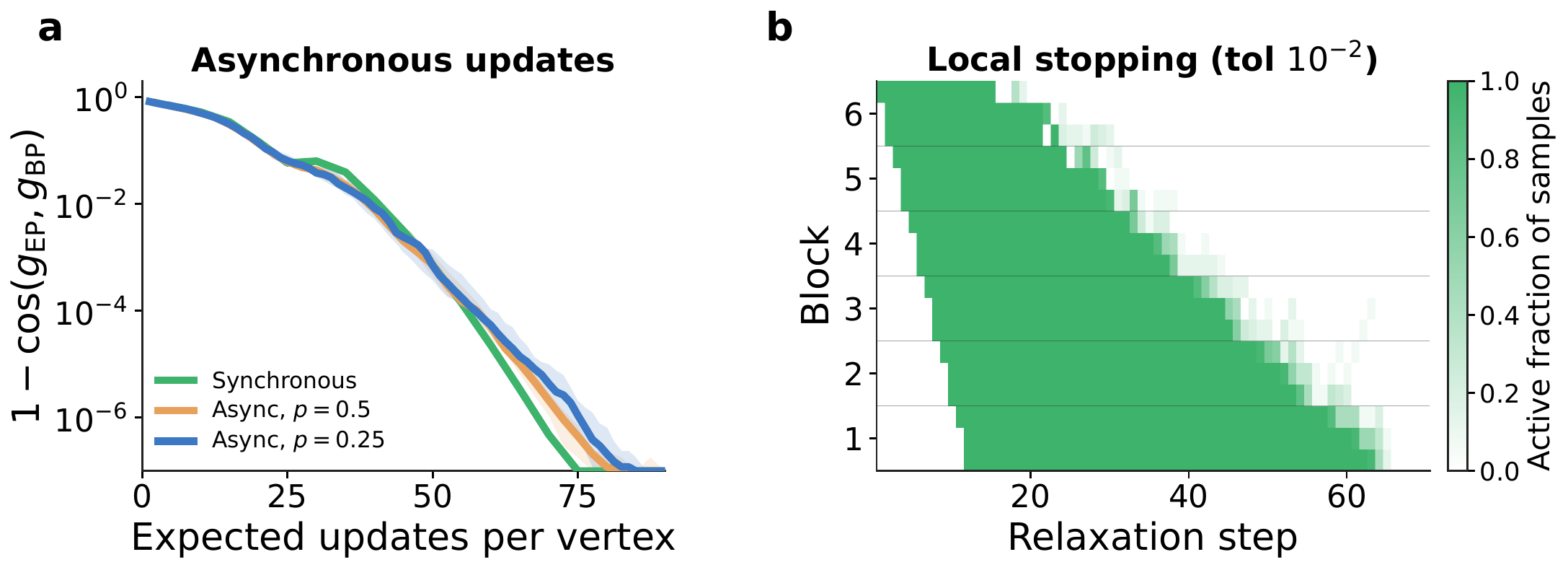}
  \end{minipage}\hfill
  \begin{minipage}[t]{0.40\linewidth}
    \vspace{3pt}
    \noindent{\small\sffamily\bfseries c}\par\vspace{3pt}
    \centering
    \scriptsize
    \setlength{\tabcolsep}{3pt}
    \renewcommand{\arraystretch}{1.15}
    \begin{tabular}{lcccc}
      \toprule
      Non-ideality & TanPC & \dpc & PAT & Twin \\
      \midrule
      None (ideal) & 53.91 & 54.22 & 53.91  & 54.22 \\
      Mismatch     & 55.44 & 55.72 & 57.09  & 98.62 \\
      Two branches & 55.91 & 56.22 & 58.18  & 116.13 \\
      Saturation   & 66.86 & 68.36 & 192.00 & 229.46 \\
      Weight bits  & 56.99 & 57.43 & 57.83  & 92.79 \\
      Combined     & 69.04 & 69.58 & 115.84 & 236.65 \\
      Weight noise & 54.70 & 54.93 & 54.65  & 54.51 \\
      \bottomrule
    \end{tabular}
  \end{minipage}
  \caption{Hardware experiments on the 6-block transformer after 1000 steps of training. (a)~Convergence of the update
  to the backpropagation gradient when each vertex updates with probability $p$. (b)~Fraction of samples in which each
  vertex (three per block) is active, with local stopping at tolerance $10^{-2}$. (c)~Validation perplexity on the simulated chip at the
  strongest setting of each non-ideality, mean over three runs; settings and
  standard deviations are in Table~\ref{tab:analog-full}.}
  \label{fig:hardware-main}
  \vspace{-5pt}
\end{figure}

\paragraph{Asynchronous updates.} On physical hardware each vertex is an independent device, with no shared clock:
its updates may arrive late, out of order, or not at all. The relaxation must therefore converge without relying on
every vertex updating at every step, or in step with the others. We model this by letting each vertex, at every
relaxation step, update with probability $p$ and otherwise keep its state and its momentum. For the same expected updates per vertex, asynchronous relaxation converges to the backpropagation gradient at a rate comparable to synchronous relaxation (Figure~\ref{fig:hardware-main}a). At 50 expected updates per vertex (Figure~\ref{fig:ablations}), final validation perplexity for both TanPC and \dpc with $p=0.5$ and $p=0.25$ remains within $0.02$ of the synchronous baseline. Performance thus depends primarily on the number of updates rather than their order.

\paragraph{Local stopping.} Each vertex should stop independently without central coordination. We test this by letting each vertex stop once its residual falls below a tolerance. Relaxation ends when all vertices have stopped. At a tolerance of $10^{-2}$, the update matches the backpropagation gradient and final perplexity stays within $0.01$ of the fixed budget for both TanPC and \dpc. Switching off idle vertices on physical hardware can save about $30\%$ of updates and their associated energy consumption without compromising accuracy (Figure~\ref{fig:hardware-main}b).

\subsection{Analog non-idealities}
\label{sec:analog}

Following the non-ideality models of \citet{jeong2026circuit}, we simulate an analog chip where
each weight is stored as device conductances, and train the reference model on it with 100 relaxation steps. We compare TanPC and \dpc with a
digital twin, trained by backpropagation on the ideal network and deployed on the chip, and with physics-aware
training (PAT; \citealp{wright2022deep}), which runs the forward pass on the chip and backpropagates
through the ideal network (Figure~\ref{fig:hardware-main}c; Appendix~\ref{app:analog}). A fixed
mismatch of the gains, never observed by the learner, costs TanPC and \dpc at most 2 perplexity, while the twin degrades to
99 with one device per weight and 116 with two. Saturation of the conductances costs TanPC and \dpc at most 14, while PAT shows a
substantial degradation. Weights stored using 2 bits cost TanPC and \dpc 3 perplexity, against 39 for a
network trained at full precision and rounded. With all three combined, TanPC and \dpc stay within 16 perplexity of the ideal
chip, against 62 for PAT and 182 for the twin. Under weight noise, a fresh fluctuation of each
weight at every use, both forms compute their errors from displacements, \eqref{eq:tan-errors} and
\eqref{eq:live-errors}, so the noise multiplies the displacement rather than the activity (Appendix~\ref{app:analog}):
at 5\%, TanPC and \dpc lose 0.8 and 0.7 perplexity.

\section{Related Works}
\label{sec:related}

Predictive coding was introduced as a model of hierarchical processing in the visual cortex \citep{rao1999predictive}
and developed into a general theory of cortical function \citep{friston2005theory}. It was later shown to
approximate backpropagation when used to train neural networks \citep{approxerror2017whittington}. The approximation
becomes exact with scheduled updates \citep{song2020can, salvatori2022reverse} or under the fixed prediction assumption
\citep{millidge2022arbitrary}, and both PC and EP approximate backpropagation in the limit of an infinitesimal nudge
\citep{infinitesimal2023millidge}. All these results assume that inference reaches its equilibrium.

In practice, a recent benchmark showed that PC degrades beyond five to seven layers \citep{benchmarking2025pinchetti}.
Applied works approach this problem by rebalancing the energy across layers
\citep{qi2026toward}, by linearising inference with a meta-prediction loss \citep{ha2026stable}, or by relaxing the
prediction errors instead of the states, which converges faster but needs global signaling \citep{goemaere2025epc}. PC networks have also been trained with EP on ImageNet
\citep{pcep2026kerjan}, and applied to deep equilibrium models to reach a large effective depth
\citep{salvatori2026circular}. A more theoretical line traces the failure to the ill-conditioning of inference
\citep{mupc2025innocenti}, bypasses the chain of Jacobians with feedback from the output error
\citep{mohammadi2026highways}, or adds layer-local Lagrange multipliers \citep{pcalm2026seely}, matching backpropagation on very deep networks
but only on MNIST and Fashion-MNIST. We extend the conditioning analysis to any differentiable network and scale our method to large language models.

Precision engineering is rooted in the brain-plausible formulation of PC \citep{friston2008hierarchical} and has recently
been identified as a main open challenge for its implementation \citep{salvatori2026neuromimetic}, yet most PC literature in
machine learning uses uniform precisions \citep{approxerror2017whittington, associative2021salvatori, faster2026pinchetti}. Some recent works
use them to balance the energy across layers \citep{qi2026toward}, or track them online with hierarchical Gaussian
filters to replace the relaxation with closed-form updates \citep{baskakovs2026closed}. Closest to our work, it has been shown that under the
fixed prediction assumption the hidden-layer precisions leave the weight update unchanged \citep{rosenbaum2022relationship}.
We prove that the same holds without this assumption, at the equilibrium of the relaxation for a small nudge, which
leaves the precisions free to condition inference.

\section{Conclusions}
\label{sec:conclusion}

We have shown that, in the small-nudge regime of PC-EP, inference in any differentiable network is a linear system
whose condition number is set by the gains of the layers. Since the precisions change the speed of inference but not
the update, they can be set from these gains to bound the condition number by the squared depth, and heavy ball then
converges in a number of steps linear in depth. This rescaling, however, makes the response of early layers to the
nudge orders of magnitude smaller than their activity, so that in single precision it is rounded away. We propose TanPC and \dpc, which solve this by storing each layer's displacement apart from its activity:
TanPC keeps a frozen copy of the forward pass to evaluate its derivatives, while \dpc evaluates them at the current
state. Unlike previous works, which truncate the
relaxation or replace it with a backward pass, we relax to convergence, reaching the equilibrium at which
the PC update matches the backpropagation gradient. In this way, PC-EP trains a ViT-Ti/16 on ImageNet and a
Qwen3-0.6B language model on 1B tokens to the performance of backpropagation, to our knowledge the largest models
trained with predictive coding. As a first step towards deployment, simulations show that this relaxation needs no
global clock and tolerates analog non-idealities far better than backpropagation, although it remains to be tested on
physical devices. Finally, exploring the optimisation opportunities and limitations that only appear at scale
requires large computational resources, and we leave it to future work.

\newpage

\bibliography{references}
\bibliographystyle{plainnat}

\newpage

\appendix

\section{Algorithms}
\label{app:algorithm}

Algorithm~\ref{alg:precisions} computes the equilibrated precisions at the free state, and
Algorithms~\ref{alg:tanpc} and~\ref{alg:livepc} give one training step with TanPC and with \dpc, with a fixed number
$T$ of relaxation steps. Here $\mathbf{J}$ collects the Jacobians $\mathbf{J}_{ij}$ of all edges, so that
$(\mathbf{I} - \mathbf{J})\Delta\mathbf{x}$ and $(\mathbf{I} - \mathbf{J})^{\top}\boldsymbol{\Pi}\boldsymbol{\varepsilon}$
are computed vertex by vertex with one Jacobian-vector and one vector-Jacobian product per edge, $\nabla C$ is the
gradient of the cost at the output, and $\boldsymbol{\sigma}^{2} \odot$ multiplies the entries of vertex $i$ by
$\sigma_i^{2}$. The two methods differ only in the point at which the derivatives are evaluated: TanPC evaluates them
once, at the free state $\mathbf{x}^{*}$, while \dpc evaluates them at the live state $\mathbf{x}$, which moves with
the relaxation. For readability, the algorithms are written in the displacements and the precisions;
in practice the relaxation runs in the rescaled coordinates $\mathbf{v}$, each edge is weighted by the ratio
$\sigma_j/\sigma_i$, and the scales are kept in log space, so that no quantity leaves the range of single precision
when the scales span many decades (Appendix~\ref{app:qwen}).

\begin{algorithm}[H]
\caption{Equilibrated precisions}
\label{alg:precisions}
\begin{algorithmic}[1]
\Procedure{Precisions}{$\mathbf{x}^{*}$}
  \For{each edge $j \to i$} \Comment{gain of the edge by power iteration or Lanczos}
    \State $\mathbf{w} \gets$ random unit vector
    \For{$k = 1, \dots, K$}
      \State $\mathbf{w} \gets \mathbf{J}_{ij}^{\top} \mathbf{J}_{ij} \mathbf{w} \,/\, \|\mathbf{J}_{ij}^{\top} \mathbf{J}_{ij} \mathbf{w}\|$
             \Comment{$\mathbf{J}_{ij}$ at $\mathbf{x}^{*}_j$}
    \EndFor
    \State $\|\mathbf{J}_{ij}\| \gets \|\mathbf{J}_{ij} \mathbf{w}\|$
  \EndFor
  \State $\sigma_0 \gets 1$
  \For{$i = 1, \dots, L$} \Comment{scales, from the input to the output}
    \State $\sigma_i \gets \sum_{j \in \mathrm{pa}(i)} \|\mathbf{J}_{ij}\|\, \sigma_j$
  \EndFor
  \State $\boldsymbol{\sigma} \gets \boldsymbol{\sigma} / \sigma_L$; \ $\boldsymbol{\Pi}_i \gets \sigma_i^{-2}\mathbf{I}$ for every $i$ \Comment{output at scale one}
  \State \Return $\boldsymbol{\sigma}, \boldsymbol{\Pi}$
\EndProcedure
\end{algorithmic}
\end{algorithm}

\begin{algorithm}[H]
\caption{One training step of PC-EP with TanPC}
\label{alg:tanpc}
\begin{algorithmic}[1]
\Procedure{TanPCStep}{$\theta, \mathbf{u}, \mathbf{y}$}
  \State $\mathbf{x}^{*} \gets$ forward pass from $\mathbf{u}$ \Comment{free phase}
  \State $\boldsymbol{\sigma}, \boldsymbol{\Pi} \gets \Call{Precisions}{\mathbf{x}^{*}}$ \Comment{Algorithm~\ref{alg:precisions}}
  \State $\alpha, \mu \gets$ \eqref{eq:polyak}; \ $\Delta\mathbf{x}, \mathbf{s} \gets \mathbf{0}$
  \State $\mathbf{J}, \nabla C \gets$ at the free state $\mathbf{x}^{*}$ \Comment{fixed during the relaxation}
  \For{$t = 1, \dots, T$} \Comment{nudged phase}
    \State $\boldsymbol{\varepsilon} \gets (\mathbf{I} - \mathbf{J})\, \Delta\mathbf{x}$ \Comment{errors}
    \State $\mathbf{s} \gets \mu\, \mathbf{s} - \alpha\, \boldsymbol{\sigma}^{2} \odot
           \big[ (\mathbf{I} - \mathbf{J})^{\top} \boldsymbol{\Pi}\, \boldsymbol{\varepsilon} + \beta\, \nabla C \big]$
           \Comment{heavy ball}
    \State $\Delta\mathbf{x} \gets \Delta\mathbf{x} + \mathbf{s}$
  \EndFor
  \State \Return $\theta + \frac{\eta}{\beta} \big(\partial\hat{\mathbf{x}} / \partial\theta\big)^{\top} \boldsymbol{\Pi}\, \boldsymbol{\varepsilon}$,
         \ with $\partial\hat{\mathbf{x}} / \partial\theta$ at $\mathbf{x}^{*}$ \Comment{weight update}
\EndProcedure
\end{algorithmic}
\end{algorithm}

\begin{algorithm}[H]
\caption{One training step of PC-EP with \dpc}
\label{alg:livepc}
\begin{algorithmic}[1]
\Procedure{$\Delta$PCStep}{$\theta, \mathbf{u}, \mathbf{y}$}
  \State $\mathbf{x}^{*} \gets$ forward pass from $\mathbf{u}$ \Comment{free phase}
  \State $\boldsymbol{\sigma}, \boldsymbol{\Pi} \gets \Call{Precisions}{\mathbf{x}^{*}}$ \Comment{Algorithm~\ref{alg:precisions}}
  \State $\alpha, \mu \gets$ \eqref{eq:polyak}; \ $\Delta\mathbf{x}, \mathbf{s} \gets \mathbf{0}$; \ $\mathbf{x} \gets \mathbf{x}^{*}$
  \For{$t = 1, \dots, T$} \Comment{nudged phase}
    \State $\mathbf{J}, \nabla C \gets$ at the live state $\mathbf{x}$ \Comment{change with $\mathbf{x}$}
    \State $\boldsymbol{\varepsilon} \gets (\mathbf{I} - \mathbf{J})\, \Delta\mathbf{x}$ \Comment{errors}
    \State $\mathbf{s} \gets \mu\, \mathbf{s} - \alpha\, \boldsymbol{\sigma}^{2} \odot
           \big[ (\mathbf{I} - \mathbf{J})^{\top} \boldsymbol{\Pi}\, \boldsymbol{\varepsilon} + \beta\, \nabla C \big]$
           \Comment{heavy ball}
    \State $\Delta\mathbf{x} \gets \Delta\mathbf{x} + \mathbf{s}$; \ $\mathbf{x} \gets \mathbf{x} + \mathbf{s}$
  \EndFor
  \State \Return $\theta + \frac{\eta}{\beta} \big(\partial\hat{\mathbf{x}} / \partial\theta\big)^{\top} \boldsymbol{\Pi}\, \boldsymbol{\varepsilon}$,
         \ with $\partial\hat{\mathbf{x}} / \partial\theta$ at $\mathbf{x}$ \Comment{weight update}
\EndProcedure
\end{algorithmic}
\end{algorithm}

\section{Empirical validation of the theory}
\label{app:empirical}

This appendix checks two predictions of Section~\ref{sec:methods} on the reference model
(Appendix~\ref{app:reference}): that heavy ball with equilibrated precisions needs a number of relaxation steps that
grows at most linearly with depth (Fix~\ref{fix:heavy-ball}), and that more relaxation steps alone do not bring PC-EP
with uniform precisions to backpropagation, while equilibrated precisions do (Observation~\ref{obs:linear} and
Fix~\ref{fix:precisions}).

\subsection{Relaxation steps across depth}
\label{app:depth}

\begin{figure}[H]
  \centering
  \includegraphics[width=0.85\linewidth]{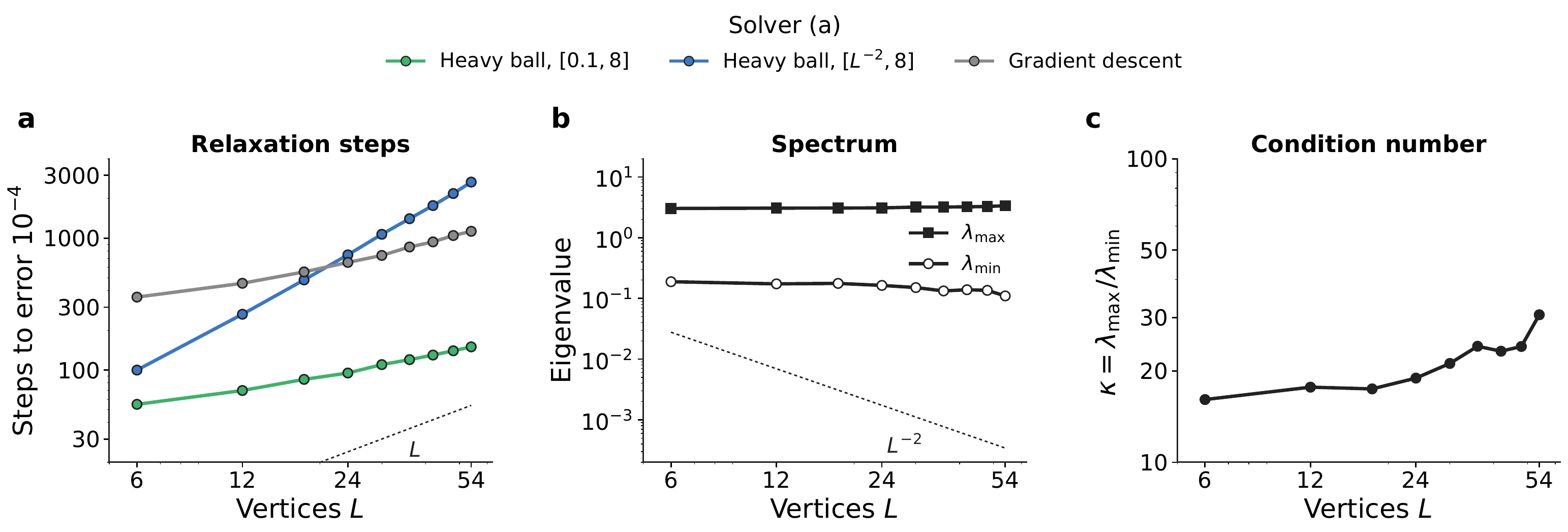}
  \caption{Relaxation across depth: the reference transformer with 2 to 18 blocks ($L$ vertices, three per block),
  tangent model with equilibrated precisions, fp64. (a)~Relaxation steps until the relative error of the update to
  the backpropagation gradient falls below $10^{-4}$, for heavy ball on the band $[0.1, 8]$, heavy
  ball on the worst-case band $[L^{-2}, 8]$, and gradient descent; median and range over four batches. The dotted line
  is $L$. (b)~Extreme eigenvalues of the equilibrated Hessian (Lanczos); the dotted line is the lower bound $L^{-2}$ of
  Proposition~\ref{prop:equilibration}. (c)~Condition number. Networks after 1000 steps of backpropagation.}
  \label{fig:depth}
\end{figure}

We test the depth dependence of \eqref{eq:ticks-heavy-ball} on the reference model with 2 to 18
blocks ($L = 6$ to $54$ vertices) at fixed width, after 1000 steps of backpropagation.
At each depth we relax the tangent model with equilibrated precisions in double precision, on four held-out batches,
and count the steps until the update is within a relative error of $10^{-4}$ of the backpropagation gradient
(Figure~\ref{fig:depth}a). The scales follow the per-edge rule \eqref{eq:scales}, so that
Proposition~\ref{prop:equilibration} applies. With the band $[0.1, 8]$, the number of steps grows sublinearly, from 55
at $L = 6$ to 150 at $L = 54$ after training (a fitted exponent of about 0.5), while a local relaxation, which moves
information by one vertex per step, needs at least about $L$. The spectrum is far better than the worst case of
Proposition~\ref{prop:equilibration} (Figure~\ref{fig:depth}b,c): $\lambda_{\max}$ stays between 3.0 and 3.4 at every
depth, below the bound $(1 + \sqrt{2})^{2} \approx 5.8$, while $\lambda_{\min}$ decreases only from 0.19 to 0.11, more
than two orders of magnitude above $L^{-2}$ at $L = 54$, so that $\kappa$ grows only from about 16 to 31. Tuning heavy ball to the worst-case band $[L^{-2}, 8]$ is conservative: it converges, but needs up to 18 times more
steps, and, from $L \approx 20$ onwards, more steps than gradient descent.

\subsection{More relaxation steps with uniform and equilibrated precisions}
\label{app:figures}

\begin{figure}[H]
  \centering
  \includegraphics[width=0.75\linewidth]{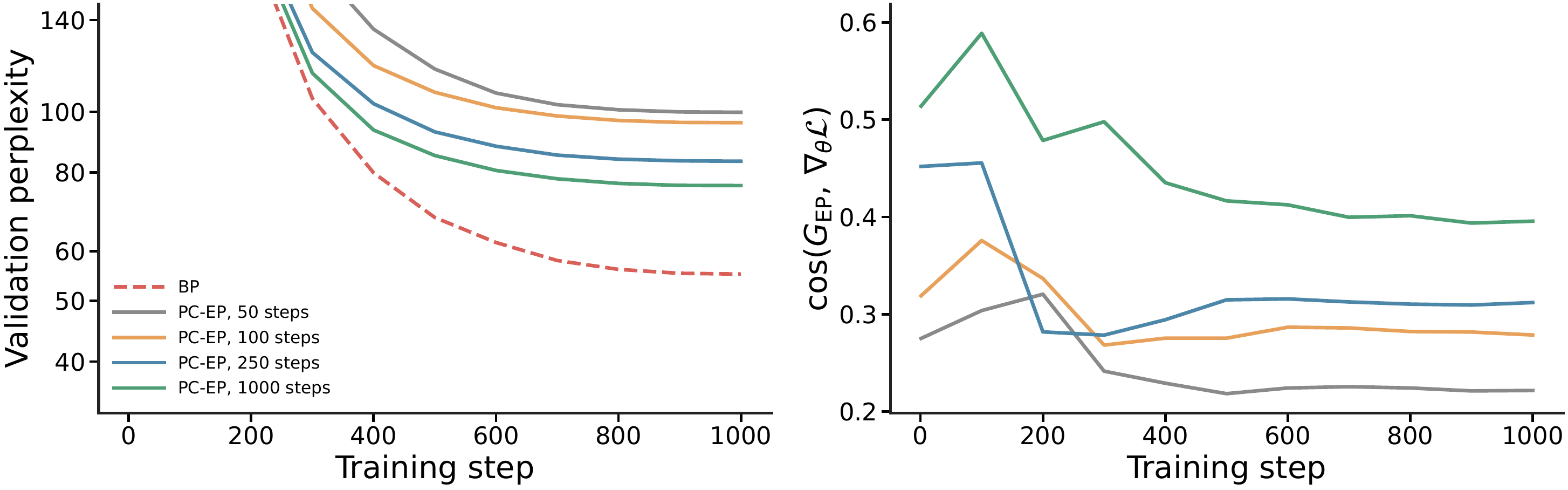}
  \caption{PC-EP with uniform precisions on the 6-block transformer, fp64, with 50, 100, 250 and 1000 relaxation
  steps per nudged phase. Left: validation perplexity; right: cosine between the PC-EP update and the backpropagation
  gradient. More relaxation steps improve both (final perplexity 99.8, 96.1, 83.4 and 76.3, against 55.1 for
  backpropagation), but the cosine stays below 0.6, and below 0.4 at the end of training.}
  \label{fig:standard-pc-sweep}
\end{figure}

\begin{figure}[H]
  \centering
  \includegraphics[width=0.75\linewidth]{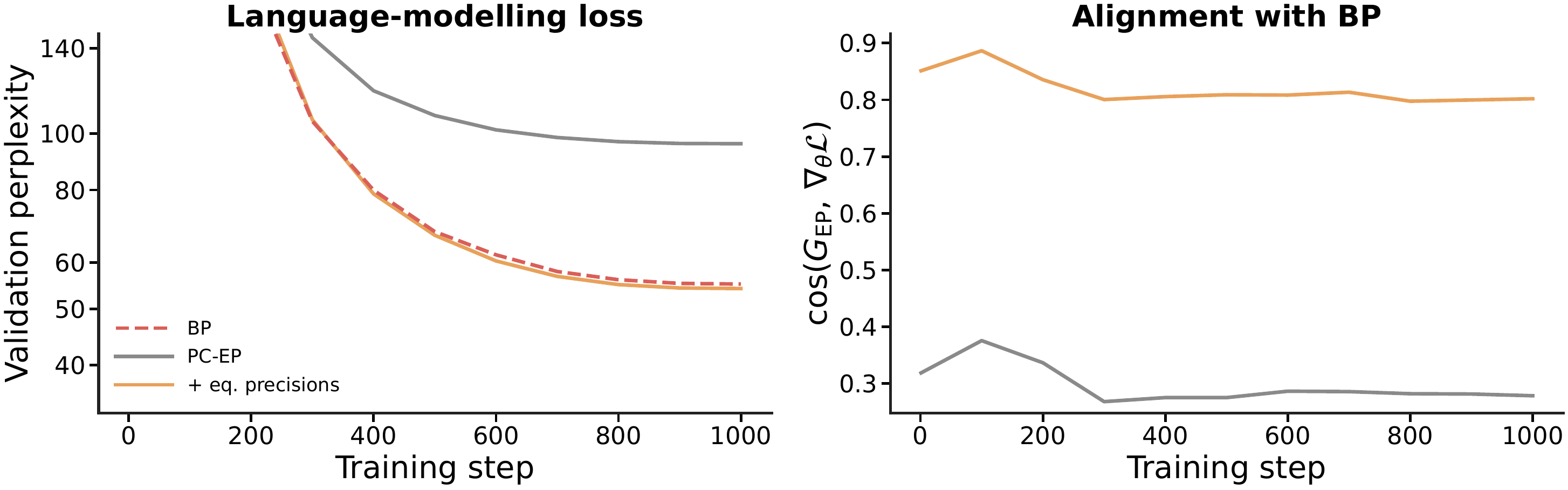}
  \caption{Equilibrated against uniform precisions with 100 relaxation steps of gradient descent, fp64. With
  equilibrated precisions PC-EP reaches the perplexity of backpropagation (54.2 against 55.1; uniform precisions: 96.1),
  and the cosine with the backpropagation gradient rises from about 0.28 to about 0.80.}
  \label{fig:appendix_eqprec100}
\end{figure}

With uniform precisions, increasing the number of relaxation steps improves PC-EP, but it remains below
backpropagation (Figure~\ref{fig:standard-pc-sweep}); with equilibrated precisions, 100 steps of gradient descent reach
it (Figure~\ref{fig:appendix_eqprec100}).

\section{Vertices of a transformer block}
\label{app:block}

\begin{figure}[h]
  \centering
  \includegraphics[width=0.75\linewidth]{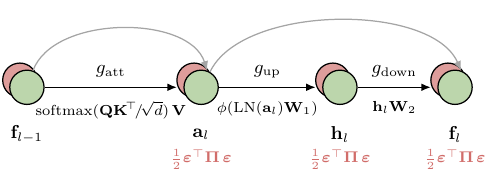}
  \caption{Vertices of transformer block $l$. Each vertex holds a value node and an error node, as in
  Figure~\ref{fig:pc_background}, and adds $\tfrac{1}{2}\boldsymbol{\varepsilon}^{\top}\boldsymbol{\Pi}\boldsymbol{\varepsilon}$
  to the energy. Straight arrows are the edges of attention and of the two MLP projections; curved arrows are the
  residual connections.}
  \label{fig:block}
\end{figure}

All our transformers are predictive coding networks with three vertices per block (Figure~\ref{fig:block}): the
residual stream after attention $\mathbf{a}_l$, the hidden activation of the MLP $\mathbf{h}_l$, and the residual
stream after the MLP $\mathbf{f}_l$, which is the input of the next block. Their predictions are
\begin{equation*}
  \hat{\mathbf{a}}_l = \mathbf{f}_{l-1} + g_{\mathrm{att}}(\mathbf{f}_{l-1}), \qquad
  \hat{\mathbf{h}}_l = g_{\mathrm{up}}(\mathbf{a}_l) = \phi\big(\mathrm{LN}(\mathbf{a}_l)\mathbf{W}_1\big), \qquad
  \hat{\mathbf{f}}_l = \mathbf{a}_l + g_{\mathrm{down}}(\mathbf{h}_l) = \mathbf{a}_l + \mathbf{h}_l\mathbf{W}_2 .
\end{equation*}
The residual connections are edges of gain one, so $\mathbf{f}_l$ has two parents, $\mathbf{a}_l$ and $\mathbf{h}_l$,
and $\mathbf{a}_l$ two children, $\mathbf{h}_l$ and $\mathbf{f}_l$; hence $c = 2$ in \eqref{eq:kappa-bound}.
Attention, with its queries, keys and scores, and the layer norms lie inside the edges: they are evaluated as part of
the prediction and are not relaxed. A network of $B$ blocks thus has $L = 3B$ vertices.

\section{Reference model: experimental details}
\label{app:reference}

The reference model is used in Section~\ref{sec:methods}, in Section~\ref{sec:hardware} and in
Appendix~\ref{app:empirical}.

\paragraph{Data and evaluation.} TinyStories \citep{eldan2023tinystories} (the GPT-4 version), tokenised with a byte-level BPE
of 8192 tokens trained on the first 200 MB of the training split, which form the training stream. Every run has its
own initialisation and reads batches of 32 sequences of 64 tokens from its own disjoint slice of about 3M tokens of the
stream. Validation perplexity is measured every 100 steps on a fixed set of 20 batches of 16 sequences of 64 tokens of
the validation split, and the cosine between the update and the backpropagation gradient on the first of these batches.

\paragraph{Architecture.} A pre-norm transformer with 6 blocks of width 128, 4 attention heads and a GELU MLP of width
512, with residual connections and a context of 64 tokens. The embedding is normalised, queries and keys are normalised
with a logit scale of 4, and the layer norms have a variance floor of 0.1. Each block has three vertices ($L = 18$):
the stream after attention, the MLP hidden layer and the stream after the MLP. The output layer, which maps the last
vertex to the logits, is part of the cost $C$; as in EP, its gradient is computed locally at the output, from the free
state and the label.

\paragraph{Training.} AdamW with learning rate $2.5 \cdot 10^{-4}$, warm-up of 200 steps and cosine decay to zero,
weight decay 0.01 and gradient clipping at 0.25, for 1000 steps; backpropagation uses the same settings.

\paragraph{Inference.} All methods use $\beta = 0.05$. Standard PC-EP relaxes the two nudges $+\beta$ and $-\beta$
by gradient descent with step $1/(1.3\,\hat\lambda_{\max})$, where $\hat\lambda_{\max}$ is estimated by power iteration; with equilibrated precisions
the step is $1/8$. Equilibrated precisions use the per-edge rule \eqref{eq:scales} on the graph of a block: the stream after
attention has the previous stream as its only parent, the MLP hidden layer the stream after attention, and the stream
after the MLP has two parents, the stream after attention through the residual connection (gain one) and the hidden
layer through the output projection. The other gains are estimated per sample with 10 steps of power iteration
(Appendix~\ref{app:equilibration-dag}) and floored at $10^{-6}$, which only enlarges the scales and leaves
Proposition~\ref{prop:equilibration} unchanged. Heavy ball uses the constants \eqref{eq:polyak} on the band $[0.1, 8]$; TanPC and \dpc use heavy
ball on the same band with a one-sided nudge. All runs are in double precision, except those of
Figure~\ref{fig:ablations}b, in single precision.

\section{Qwen3-0.6B on FineWeb-Edu: experimental details}
\label{app:qwen}

This appendix gives the setup of Section~\ref{sec:qwen} and the training curves of its runs.

\paragraph{Data and evaluation.} FineWeb-Edu \citep{fineweb2024penedo} (the 10B-token sample), tokenised with the
Qwen3 tokenizer: the first 100M tokens form the validation stream and the following tokens the training stream.
Validation perplexity is measured every 250 steps on a fixed set of 64 held-out sequences of 512 tokens, and the cosine
between the PC-EP update and the backpropagation gradient on a fixed held-out batch every 500 steps.

\begin{table}[H]
  \centering
  \caption{Settings of the Qwen3-0.6B runs. All settings except the inference rows are shared by the backpropagation
  twin.}
  \label{tab:qwen-hparams}
  \small
  \begin{tabular}{@{}lp{0.68\linewidth}@{}}
    \toprule
    Architecture & Qwen3-0.6B, 28 blocks, width 1024, grouped-query attention (16 query and 8 key-value heads of
                   size 128), SwiGLU MLP of width 3072, RMSNorm, query-key normalisation, rotary embeddings
                   (base $10^{6}$), context 512, vocabulary 151{,}936, tied embeddings (596M parameters) \\
    Architectural changes & $1/\sqrt{28}$ scale on both residual branches (one over the square root of the number of blocks) \\
    Vertices & 3 per block ($L = 84$): stream after attention, MLP hidden, stream after MLP \\
    Optimiser & Muon \citep{jordan2024muon} (lr 0.02) on block matrices; AdamW (lr $6\cdot 10^{-4}$, weight decay 0.1) on embeddings and
                normalisation gains; gradient clipping 1.0, warm-up 100 steps, cosine decay to a tenth over 25{,}431
                steps, of which the first 10{,}173 are run \\
    Spectral cap & largest singular value $\leq 8$ on every block matrix after each update \\
    Batch & 192 sequences of 512 tokens (98k tokens), 10{,}173 steps (1B tokens), in data parallel on 6 (\dpc),
            8 (TanPC) and 3 (backpropagation) GPUs \\
    \midrule
    Inference & \dpc (Fix~\ref{fix:live}) and TanPC (Fix~\ref{fix:tangent}), equilibrated precisions, heavy ball,
                $\beta = 0.05$ \\
    Scales & per-edge rule \eqref{eq:scales} with the maximum over the parents in place of the sum, so that each row of
             rescaled gains sums to at most twice the cap (Remark~\ref{rem:cap}); the attention gain floored at 1 and the other gains at $10^{-3}$; every
             rescaled edge, residual connection included, of gain at most 0.6, and the range capped at 62 decades;
             in log space, with edge ratios $\sigma_j/\sigma_i$ in place of the precisions \\
    Preconditioner & the step of vertex $i$ divided by $1 + \sum_k (\sigma_i \|\mathbf{J}_{ki}\| / \sigma_k)^2$
                     over its children $k$, a bound on the diagonal block of the rescaled matrix \\
    Band & $[0.38,\; 0.88\,\hat\lambda_{\max}]$, $\hat\lambda_{\max}$ an upper bound on $\lambda_{\max}$ computed at
           every step from the norms of the blocks \\
    Stopping & largest change of the errors below $1\%$, checked every 4 steps after a minimum of 68; ceiling 500
               steps \\
    Numerics & fp32 state and errors; bf16 matrix products, except the feedforward pass, the attention scores of the
               relaxation (\dpc) and the output head (TF32); TanPC keeps a bf16 copy of the free state and its attention
               probabilities in fp16; validation with fp32 attention for \dpc and backpropagation, bf16 for TanPC \\
    Gate & samples whose relaxation does not contract, or is not finite, are dropped from the update \\
    \bottomrule
  \end{tabular}
\end{table}

\begin{figure}[H]
  \centering
  \includegraphics[width=0.72\linewidth]{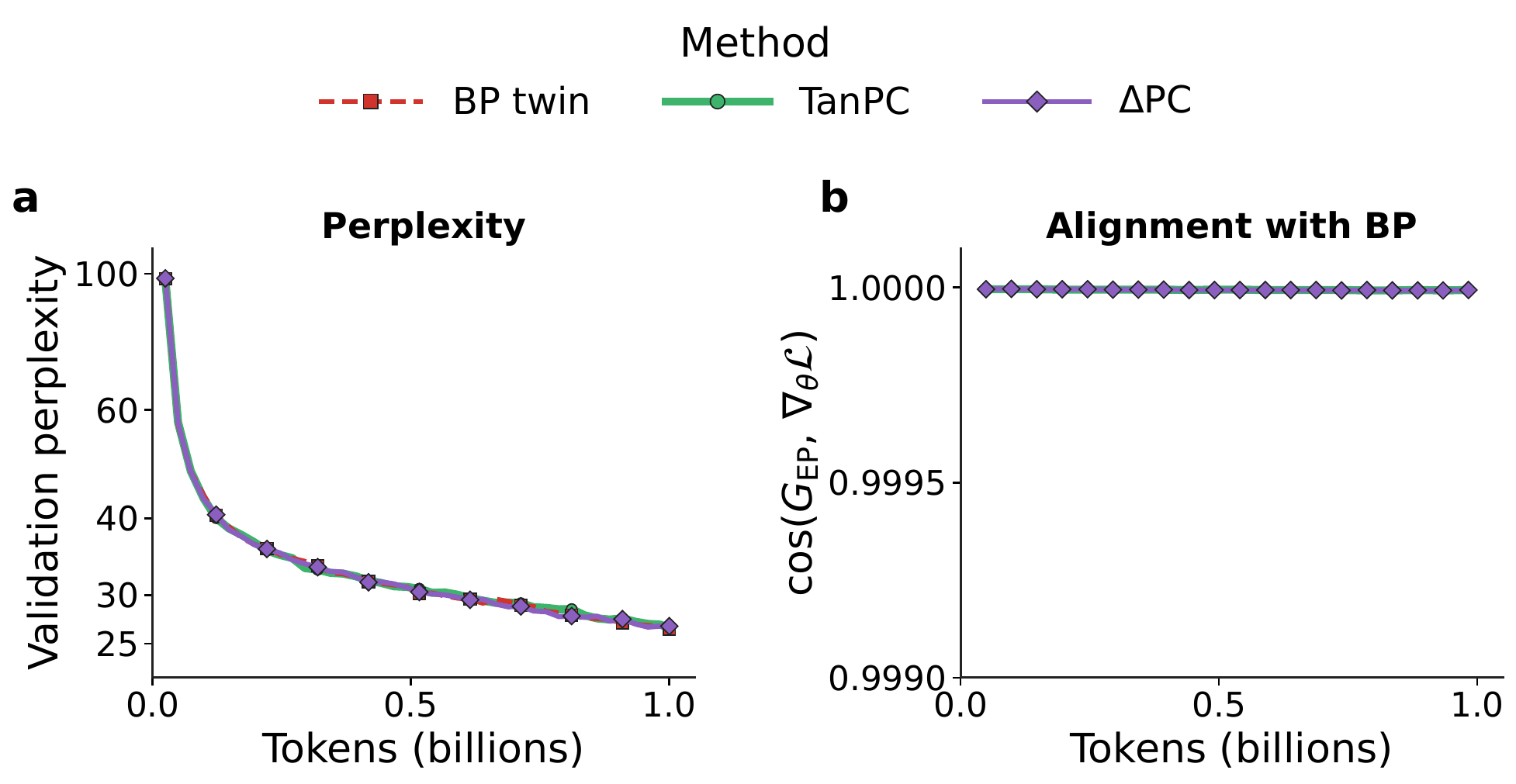}
  \caption{Training curves of the Qwen3-0.6B runs. (a)~Validation perplexity of \dpc, TanPC and the backpropagation
  twin (BP). (b)~Cosine between the PC-EP update and the backpropagation gradient on a held-out batch every 500 steps.}
  \label{fig:qwen-curves}
\end{figure}

\paragraph{Spectral cap.} At the scale of the Qwen3-0.6B and ViT experiments, each run is expensive, and we could
not explore thoroughly the issues and optimisation opportunities that only appear at scale. As a safeguard, in both
experiments we rescale every block matrix after each optimiser step so that its largest singular value is at most 8,
in all runs, backpropagation included, so that all runs train the same model. The analysis does not require it:
Proposition~\ref{prop:equilibration} bounds $\lambda_{\max}$ for any weights. What depends on the gains of the layers
is the range of the scales $\sigma_i$, and the cap prevents a possible drift of the gains over long training from
widening it beyond the range of single precision. The largest gain product of a block reaches the cap $8^2$ within the
first 0.15B tokens in both runs, and $\hat\lambda_{\max}$ then stays between 1.7 and 1.9 with both methods. The relaxation is stable as long as
$\lambda_{\max}$ is below the sum of the edges of the band, $0.38 + 0.88\,\hat\lambda_{\max}$ (Remark~\ref{rem:band});
since $\hat\lambda_{\max}$ bounds $\lambda_{\max}$ from above, this holds whenever
$\hat\lambda_{\max} < 0.38/0.12 \approx 3.2$, as it does throughout training. We ablate
the cap on Qwen3-0.6B trained with backpropagation (Table~\ref{tab:cap-ablation}): at 250M tokens it costs about 2
perplexity points.

\begin{table}[h]
  \centering
  \caption{Ablation of the spectral cap on Qwen3-0.6B trained with backpropagation: validation perplexity at 250M
  tokens (2543 steps of a schedule set for 2.5B tokens; batch $192 \times 512$; one run per setting). The branch
  scale multiplies the output of every attention and MLP branch.}
  \label{tab:cap-ablation}
  \begin{tabular}{lcc}
    \toprule
    Spectral cap & Branch scale & Perplexity \\
    \midrule
    none & $1/\sqrt{28}$ & 32.36 \\
    8 (ours) & $1/\sqrt{28}$ & 34.64 \\
    4 & $1/\sqrt{28}$ & 39.46 \\
    8 & 1 & 34.56 \\
    \bottomrule
  \end{tabular}
\end{table}

\paragraph{Range of the scales.} The range of the scales grows as the gains reach the cap, to 62 decades, the cap of the
range, with both methods. It is representable in single precision only in log space.

\paragraph{Per-sample gate.} Sequences whose relaxation does not contract, or is not finite, are dropped from the
update. Over the 1.95M sequences of the run, the gate dropped 14 sequences with \dpc and 8 with TanPC, at most two
in a batch of 192.

\section{Computational cost}
\label{app:cost}

This appendix measures the cost of a training step of TanPC and \dpc on Qwen3-0.6B (Appendix~\ref{app:qwen}), in
floating-point operations (FLOPs) and in wall-clock time, against backpropagation. All numbers are taken at the
checkpoint after 0.5B tokens.

\paragraph{Setup.} FLOPs are counted analytically for one sequence of 512 tokens, counting the matrix products and the
element-wise operations of every phase of a step, with the causal half of the attention scores. The count of the matrix
products agrees with the one read from the compiled program to within $0.3\%$. The number of relaxation steps is the
one the stopping rule of Table~\ref{tab:qwen-hparams} reaches on FineWeb-Edu batches at this checkpoint: $85.6$ on
average (between 84 and 92), for both methods. The first step is computed in closed form, at no cost, since only the
output vertex has a non-zero gradient. In each of the others, a vertex that the nudge has not yet reached is skipped,
since its displacement and its error are still zero (Section~\ref{sec:hardware}). Wall-clock times are measured on
6 H100 GPUs in data parallel, with the same weights, batches of 192 sequences and the same data for the three methods.

\begin{table}[!htb]
  \centering
  \caption{FLOPs per sequence of 512 tokens on Qwen3-0.6B, by phase of the training step, and wall-clock time of a
  step of 192 sequences on 6 H100 GPUs. For backpropagation, the relaxation row is the backward pass through the
  activations and the readout row the gradient of the weights.}
  \label{tab:cost}
  \small
  \begin{tabular}{@{}lrrr@{}}
    \toprule
    & Backpropagation & TanPC & \dpc \\
    \midrule
    Free phase (forward pass) & 0.64 TF & 0.98 TF & 0.80 TF \\
    Precisions (edge gains) & -- & 5.16 TF & 5.76 TF \\
    Relaxation & 0.72 TF & 60.38 TF & 108.39 TF \\
    Readout (weight update) & 0.61 TF & 0.89 TF & 1.57 TF \\
    \midrule
    Total per sequence & 1.97 TF & 67.40 TF & 116.53 TF \\
    FLOPs relative to backpropagation & $1\times$ & $34.2\times$ & $59.2\times$ \\
    \midrule
    Time per step & 0.60 s & 7.15 s & 13.68 s \\
    Time relative to backpropagation & $1\times$ & $11.9\times$ & $22.7\times$ \\
    Throughput per GPU & 105 TF/s & 302 TF/s & 273 TF/s \\
    \bottomrule
  \end{tabular}
\end{table}

\paragraph{Where the cost goes.} The relaxation accounts for $90\%$ of the FLOPs of TanPC and $93\%$ of those of \dpc
(Table~\ref{tab:cost}). The precisions cost $8\%$ and $5\%$, and the free phase and the readout about $1\%$ each. A step
of TanPC applies one Jacobian-vector and one vector-Jacobian product to every edge (Appendix~\ref{app:tangent}), about
$1.02$ TF per sequence when every vertex is active, of which $53\%$ goes to the feed-forward blocks and $47\%$ to
attention. A step of \dpc applies the same products, and also evaluates the forward pass and the gradient of the cost at
the live state, since it holds no frozen activations: $1.70$ TF per step, $1.8$ times that of TanPC. A quarter of the
relaxation of \dpc goes to the output head, whose vocabulary of 152k tokens is evaluated at every step. Skipping the
vertices that the nudge has not reached saves $30\%$ of the FLOPs of the relaxation with TanPC and $25\%$ with \dpc,
less in the latter because the output head is active from the first step.

\paragraph{FLOPs and wall-clock time.} The ratio of wall-clock time to backpropagation, $11.9$ for TanPC and $22.7$ for
\dpc, is about three times smaller than the ratio of FLOPs. The relaxation consists of large matrix products repeated
with the same weights, and runs at $2.6$ to $2.9$ times the throughput per GPU of backpropagation.

\section{ViT-Ti/16 on ImageNet-1k: experimental details}
\label{app:vit}

This appendix gives the setup of the ImageNet experiment of Section~\ref{sec:experiments} and the training curves
of its runs.

\paragraph{Data and evaluation.} ImageNet-1k \citep{deng2009imagenet}: 1.28M training images and the 50{,}000
validation images. Top-1 accuracy is measured on the full validation set after every epoch. The cosine
between the PC-EP update and the backpropagation gradient is measured on the training batch every 500 steps.

\begin{table}[!htb]
  \centering
  \caption{Settings of the ImageNet runs. TanPC and \dpc share all settings; all settings except the inference rows are
  shared by the backpropagation twin.}
  \label{tab:vit-hparams}
  \small
  \begin{tabular}{@{}lp{0.68\linewidth}@{}}
    \toprule
    Architecture & ViT-Ti/16: 12 blocks, width 192, 3 heads, MLP width 768, $16 \times 16$ patches at $112 \times 112$
                   pixels (49 tokens), fixed 2-D sine-cosine positions, classifier on the mean of the patch tokens
                   (5.7M parameters) \\
    Architectural changes & embedding normalised to unit RMS; query-key normalised attention with learned
                            temperature; $1/\sqrt{12}$ scale on both residual branches \\
    Vertices & 3 per block ($L = 36$): stream after attention, MLP hidden, stream after MLP \\
    Augmentation & random resized crop and horizontal flip, RandAugment (2 operations, magnitude 9), mixup 0.8 or
                   cutmix 1.0, label smoothing 0.1; evaluation on a $112 \times 112$ centre crop \\
    Optimiser & Muon \citep{jordan2024muon} (lr 0.02) on block matrices; AdamW (lr $5\cdot 10^{-4} \times 516/512$, $\beta_2 = 0.999$) on
                embeddings, head and vectors, with weight decay 0.05 on the embedding and head matrices \\
              & gradient clipping 1.0, warm-up 5 epochs, cosine decay to $2\%$ of the peak \\
    Spectral cap & largest singular value $\leq 8$ on every block matrix after each update \\
    Batch & 516 images on 6 GPUs in data parallel, 100 epochs (248{,}200 steps) \\
    \midrule
    Inference & TanPC (Fix~\ref{fix:tangent}) and \dpc (Fix~\ref{fix:live}), equilibrated precisions, heavy ball,
                $\beta = 0.05$ \\
    Scales & per-edge rule \eqref{eq:scales} with the maximum over the parents in place of the sum, so that each row of
             rescaled gains sums to at most twice the cap (Remark~\ref{rem:cap}); the attention gain floored at 1 and the other gains at $10^{-3}$; every
             rescaled edge, residual
             connection included, of gain at most 0.6, and the range capped at 62 decades; in log space \\
    Preconditioner & the step of vertex $i$ divided by $1 + \sum_k (\sigma_i \|\mathbf{J}_{ki}\| / \sigma_k)^2$
                     over its children $k$, a bound on the diagonal block of the rescaled matrix \\
    Band & $[0.28,\; 0.90\,\hat\lambda_{\max}]$, $\hat\lambda_{\max}$ an upper bound on $\lambda_{\max}$ computed at
           every step from the norms of the blocks \\
    Stopping & largest change of the errors below $1\%$, checked every 4 steps after a minimum of 32; ceiling 300 steps \\
    Numerics & fp32 state and errors; bf16 matrix products in the relaxation, TF32 in the feedforward pass and the
               readout; TanPC keeps a bf16 copy of the free state \\
    Gate & samples whose relaxation does not contract, or is not finite, are dropped from the update \\
    \bottomrule
  \end{tabular}
\end{table}

\begin{figure}[!htb]
  \centering
  \includegraphics[width=0.72\linewidth]{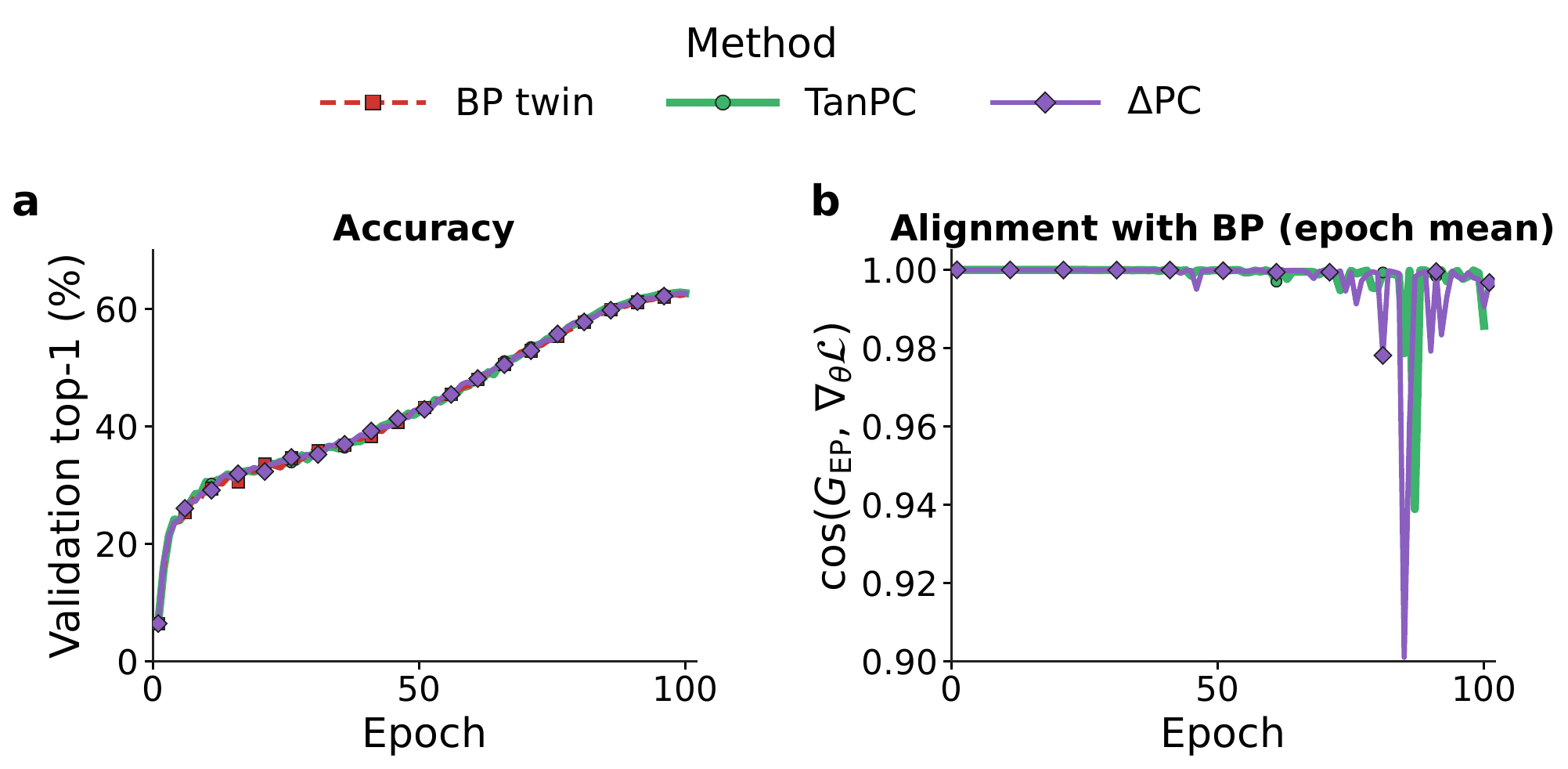}
  \caption{Training curves of the ImageNet runs. (a)~Top-1 validation accuracy of TanPC, \dpc and the
  backpropagation twin (BP) after every epoch. (b)~Cosine between the PC-EP update and the
  backpropagation gradient on the training batch every 500 steps, mean over each epoch.}
  \label{fig:vit-curves}
\end{figure}

\paragraph{Conditioning.} As in Qwen3-0.6B, the spectral cap bounds the gains of the layers: the MLP branch of every
block reaches the cap within the first five epochs, and the attention branches of most blocks follow. With the per-edge rule, $\hat\lambda_{\max}$ stays
between 1.7 and 1.9 with both forms, and the range of the scales $\sigma_i$ grows to 24 decades by the end of
training. As for Qwen3-0.6B, the band $[0.28, 0.90\,\hat\lambda_{\max}]$ is stable whenever
$\hat\lambda_{\max} < 0.28/0.10 = 2.8$ (Remark~\ref{rem:band}), which holds throughout training.

\FloatBarrier
\section{Physical hardware: experimental details}
\label{app:hardware}

On physical hardware, each vertex of the network would relax as an independent unit, without a clock shared by the
whole network and without a central process deciding when inference is over, and the devices that store the weights
are imperfect. This appendix gives the setup and the full results of both parts of Section~\ref{sec:hardware}.

\subsection{Asynchronous updates and local stopping}

We test both relaxations on the reference model (Appendix~\ref{app:reference}), with equilibrated precisions and heavy ball, in single precision and with $\beta = 0.05$. Probes use four
held-out batches of 16 sequences, on the network at initialisation and after 1000 steps of backpropagation. Training
runs last 1000 steps and share the seed, the initialisation and the data of the TanPC run of
Figure~\ref{fig:ablations}b, so that only the relaxation schedule differs; one run per schedule. The same training runs with \dpc
share the seed, the initialisation and the data of its run in Figure~\ref{fig:ablations}b; the figures of this
appendix show TanPC.

\begin{figure}[!htb]
  \centering
  \includegraphics[width=0.88\linewidth]{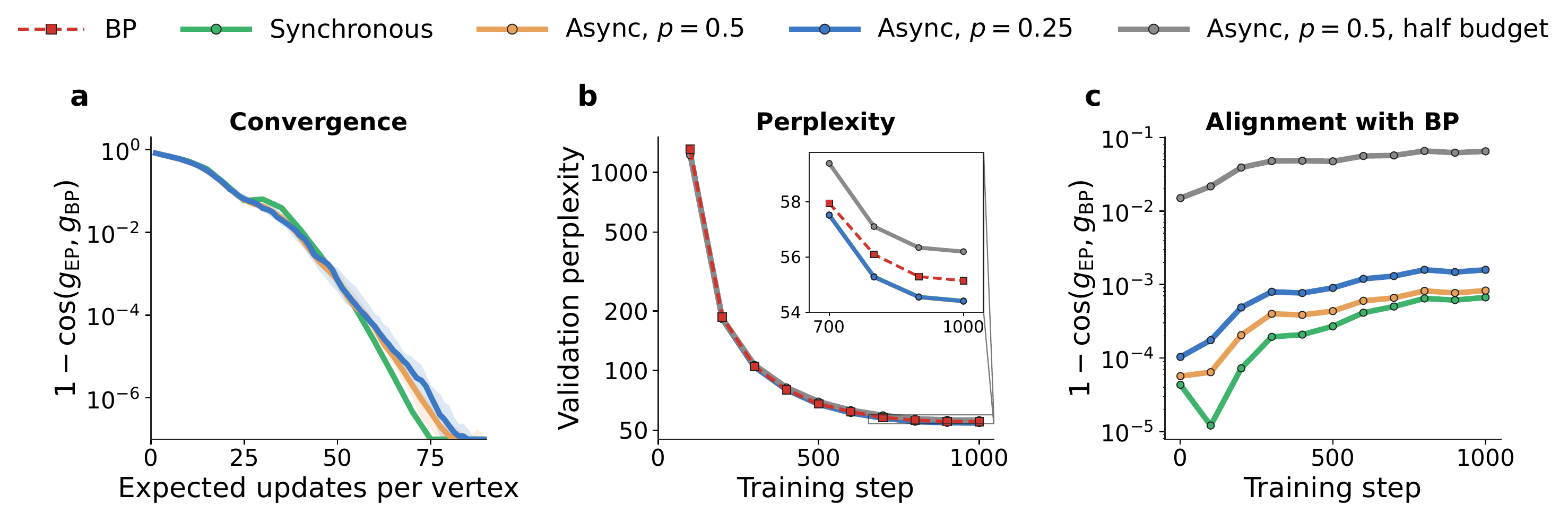}
  \caption{Asynchronous relaxation: at every step each vertex updates with probability $p$. (a)~Convergence of the
  update to the backpropagation gradient against the expected number of updates per vertex, on the trained network;
  median and range over four batches and three random update patterns. (b)~Validation perplexity during training; the
  inset zooms on the last 300 steps, where the synchronous run and the run with $p = 0.5$ lie under the run with
  $p = 0.25$. (c)~Alignment of the update with the backpropagation gradient during training. Synchronous, $p = 0.5$
  and $p = 0.25$ use 50 expected updates per vertex (50, 100 and 200 relaxation steps); the half-budget run uses 25. The
  BP curve is the backpropagation run of Figure~\ref{fig:ablations}, with its own seed and data.}
  \label{fig:hardware-async}
\end{figure}

\paragraph{Asynchronous updates.} At every relaxation step, each vertex of each sample updates with probability $p$ and
otherwise keeps its state and its momentum; $p = 1$ is the synchronous relaxation. Measured against the expected number
of updates per vertex, $p\,t$, the asynchronous relaxations converge to the backpropagation gradient at a similar rate,
slightly slower than the synchronous one (Figure~\ref{fig:hardware-async}a). At the budget of
Figure~\ref{fig:ablations}, 50 expected updates per vertex, training is unchanged: the final validation perplexity is
54.41 with synchronous updates, 54.39 with $p = 0.5$ and 54.40 with $p = 0.25$, while halving the budget raises it to
56.19 and lowers the alignment with backpropagation to about 0.93 (Figure~\ref{fig:hardware-async}b,c). The number of
updates each vertex receives matters; their order does not. With \dpc the final perplexity is 54.63 with
synchronous updates, 54.61 with $p = 0.5$ and 54.61 with $p = 0.25$, while halving the budget raises it to 56.08 and
lowers the alignment to about 0.92.

\begin{figure}[!htb]
  \centering
  \includegraphics[width=0.8\linewidth]{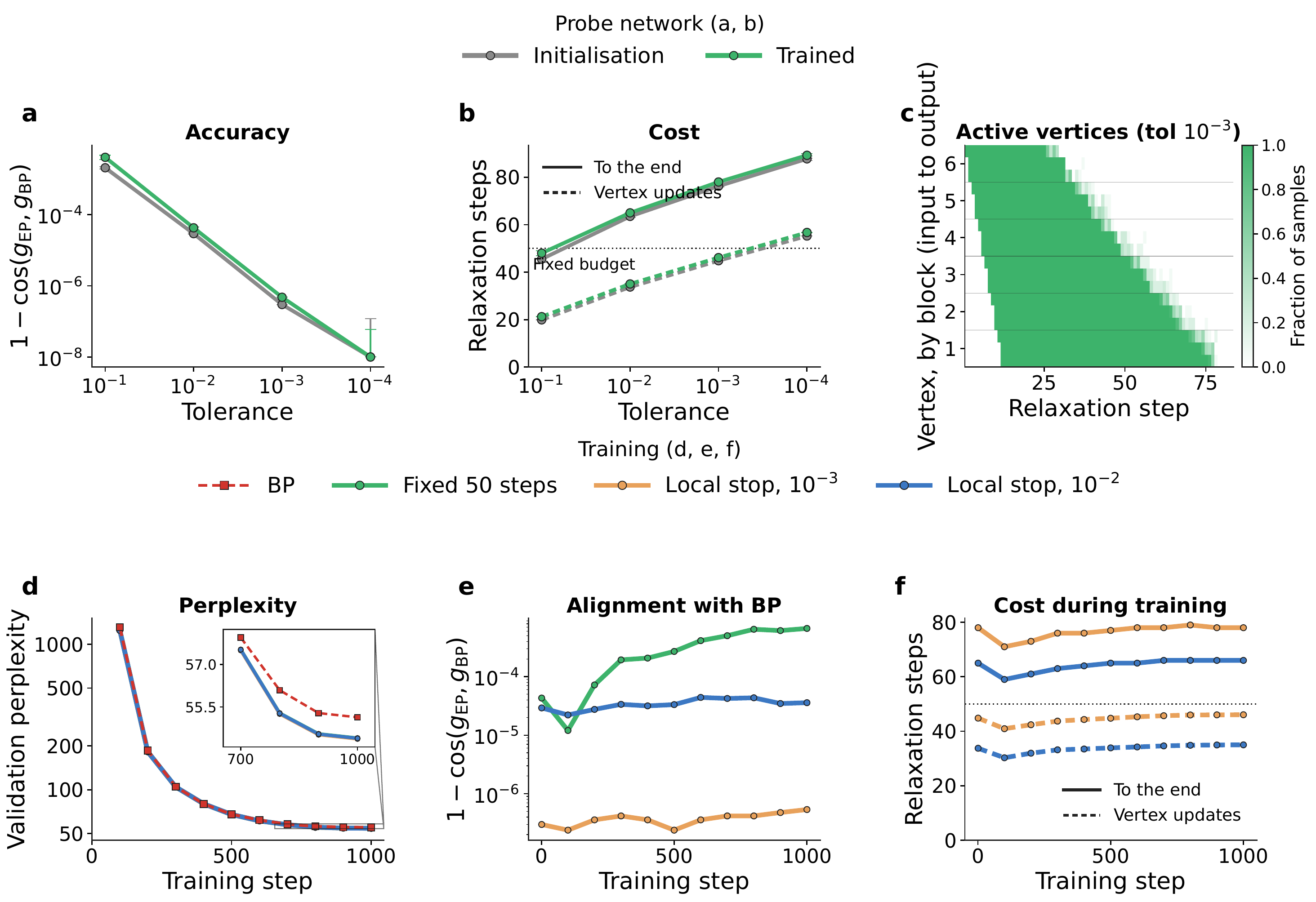}
  \caption{Local stopping: each vertex stops once its own residual falls below a tolerance times its peak residual.
  (a)~Alignment of the update with the backpropagation gradient against the tolerance, on the network at
  initialisation and after training; median and range over four batches. (b)~Relaxation steps until every vertex has
  stopped (solid) and updates performed per vertex (dashed); the dotted line is the fixed budget of
  Figure~\ref{fig:ablations}. (c)~Fraction of samples in which each vertex is active at each relaxation step, trained
  network, tolerance $10^{-3}$, vertices ordered from input to output. (d)~Validation perplexity during training; the inset
  zooms on the last 300 steps. (e)~Alignment with the backpropagation gradient during training. (f)~Relaxation steps
  (solid) and updates per vertex (dashed) during training, on a held-out batch. The BP curve is the backpropagation run
  of Figure~\ref{fig:ablations}, with its own seed and data.}
  \label{fig:hardware-local-stop}
\end{figure}

\paragraph{Local stopping.} Each vertex of each sample stops updating once its residual $\lVert \nabla_{\mathbf{v}_i} Q_\beta \rVert$
falls below a tolerance times the largest residual it has reached so far; the comparison with its own peak keeps a
vertex that the nudge has not reached yet from stopping. A sample ends when all its vertices have stopped. The rule uses
only quantities of the vertex itself, and it is sound because, with equilibrated precisions, the spectrum of the Hessian
lies in a known band, so that a small residual implies a small error. The tolerance sets the accuracy of the update
(Figure~\ref{fig:hardware-local-stop}a): at $10^{-3}$ the update matches the backpropagation gradient after
about 78 relaxation steps, during which each vertex performs about 46 updates, fewer than the 50 of
Figure~\ref{fig:ablations} (Figure~\ref{fig:hardware-local-stop}b). The saving follows from the way the nudge travels
(Figure~\ref{fig:hardware-local-stop}c): it enters at the output and reaches each vertex one step after the vertex above,
and the vertices close to the output settle first, so each vertex is idle for about 40\% of the relaxation. Training with
the local rule matches the fixed budget, and its cost stays constant during training
(Figure~\ref{fig:hardware-local-stop}d--f). At $10^{-2}$, the sample ends after about 65 relaxation steps and each vertex performs about 35 updates, $30\%$ fewer than the fixed budget, while $1-\cos$ stays below $10^{-4}$, against $7 \times 10^{-4}$ with the fixed budget (Figure~\ref{fig:hardware-local-stop}a); the vertices closest to the input, which the nudge reaches last, still perform about 50. Training at $10^{-2}$ reaches 54.40, against 54.41 with the fixed budget. With \dpc, training with the local rule reaches 54.60 at a tolerance of $10^{-3}$ and
54.62 at $10^{-2}$, against 54.63 with the fixed budget.

\subsection{Analog non-idealities}
\label{app:analog}

Table~\ref{tab:analog-full} gives the results for every setting; Figure~\ref{fig:hardware-main}c in
Section~\ref{sec:analog} shows the strongest setting of each non-ideality.

\begin{table}[!htb]
  \centering
  \caption{Validation perplexity of the network as it exists on the simulated chip, after 1000 steps of training, for every setting (mean
  $\pm$ standard deviation over three runs; lower is better). TanPC, \dpc and PAT learn on the chip; the twin is
  trained by backpropagation on the ideal network and deployed on the chip. TanPC uses independent runs, \dpc and the
  twin a shared initialisation, so each column should be read against its own first row. The last column is the cosine
  between the TanPC update and the backpropagation gradient of the network on the chip; \dpc matches it to within
  0.003. The cosines of PAT are given in the text.}
  \label{tab:analog-full}
  \small
  \setlength{\tabcolsep}{4pt}
  \begin{tabular}{llccccc}
    \toprule
    Non-ideality & Setting & TanPC & \dpc & PAT & Twin & cos \\
    \midrule
    None (ideal chip) & -- & 53.91$\pm$0.16 & 54.22$\pm$0.05 & 53.91$\pm$0.16 & 54.22$\pm$0.05 & 1.000 \\
    \midrule[\heavyrulewidth]
    \multirow{4}{*}{Static mismatch} & $\sigma = 0.1$ & 53.87$\pm$0.19 & 54.20$\pm$0.15 & 53.96$\pm$0.18 & 55.74$\pm$0.28 & 0.995 \\
     & $\sigma = 0.2$ & 54.04$\pm$0.23 & 54.37$\pm$0.20 & 54.36$\pm$0.22 & 60.46$\pm$0.60 & 0.981 \\
     & $\sigma = 0.3$ & 54.35$\pm$0.28 & 54.72$\pm$0.25 & 55.09$\pm$0.26 & 69.14$\pm$1.24 & 0.959 \\
     & $\sigma = 0.5$ & 55.44$\pm$0.30 & 55.72$\pm$0.14 & 57.09$\pm$0.32 & 98.62$\pm$2.60 & 0.902 \\
    \midrule
    \multirow{2}{*}{Two branches} & $\sigma = 0.1$ & 54.15$\pm$0.17 & 54.46$\pm$0.20 & 54.57$\pm$0.22 & 60.12$\pm$0.49 & 0.995 \\
     & $\sigma = 0.3$ & 55.91$\pm$0.37 & 56.22$\pm$0.21 & 58.18$\pm$0.45 & 116.13$\pm$1.58 & 0.959 \\
    \midrule
    \multirow{3}{*}{Saturation} & 1\% saturated & 55.73$\pm$0.30 & 55.84$\pm$0.07 & 58.83$\pm$0.18 & 67.65$\pm$0.33 & 1.000 \\
     & 10\% saturated & 60.29$\pm$0.54 & 60.55$\pm$0.09 & 88.46$\pm$0.95 & 154.38$\pm$6.29 & 1.000 \\
     & 26\% saturated & 66.86$\pm$0.70 & 68.36$\pm$0.06 & 192.00$\pm$11.96 & 229.46$\pm$6.51 & 1.000 \\
    \midrule
    \multirow{3}{*}{Weight bits} & 2 bits & 56.99$\pm$0.68 & 57.43$\pm$0.04 & 57.83$\pm$0.27 & 92.79$\pm$5.25$^{a}$ & 1.000 \\
     & 3 bits & 54.92$\pm$0.25 & 54.93$\pm$0.03 & 54.89$\pm$0.43 & 58.54$\pm$0.45$^{a}$ & 1.000 \\
     & 4 bits & 54.15$\pm$0.24 & 54.47$\pm$0.09 & 54.13$\pm$0.18 & 54.83$\pm$0.22$^{a}$ & 1.000 \\
    \midrule
    \multirow{4}{*}{Combined} & 3 bits, $\sigma = 0.3$ & 63.90$\pm$0.54 & 64.39$\pm$0.49 & 99.10$\pm$2.44 & 186.16$\pm$3.20 & 0.957 \\
     & 3 bits, $\sigma = 0.5$ & 69.04$\pm$0.62 & 69.58$\pm$0.54 & 115.84$\pm$3.95 & 236.65$\pm$0.52 & 0.892 \\
     & 4 bits, $\sigma = 0.3$ & 62.24$\pm$0.46 & 62.64$\pm$0.29 & 93.56$\pm$1.68 & 167.09$\pm$6.76 & 0.958 \\
     & 4 bits, $\sigma = 0.5$ & 65.75$\pm$0.52 & 66.06$\pm$0.28 & 103.17$\pm$1.87 & 215.21$\pm$9.36 & 0.892 \\
    \midrule
    \multirow{4}{*}{Weight noise} & $\sigma_d = 1\%$ & 53.95$\pm$0.16 & 54.24$\pm$0.05 & 53.93$\pm$0.14 & 54.22$\pm$0.05$^{b}$ & 0.999 \\
     & $\sigma_d = 2\%$ & 54.05$\pm$0.15 & 54.33$\pm$0.05 & 54.02$\pm$0.12 & 54.26$\pm$0.05$^{b}$ & 0.994 \\
     & $\sigma_d = 5\%$ & 54.70$\pm$0.08 & 54.93$\pm$0.06 & 54.65$\pm$0.08 & 54.51$\pm$0.06$^{b}$ & 0.969 \\
     & Combined $+5\%$ & 67.07$\pm$0.47 & 67.44$\pm$0.26 & 103.78$\pm$2.06 & 218.79$\pm$9.21$^{b}$ & 0.848 \\
    \bottomrule
  \end{tabular}

  \vspace{2pt}
  \raggedright\footnotesize
  $^{a}$~TanPC network trained at full precision and rounded after training.
  $^{b}$~Trained without noise, evaluated with noise.
\end{table}

\paragraph{Model, training and metrics.} The reference model is trained for 1000 steps with AdamW, with TanPC and with
\dpc, both with equilibrated precisions and heavy-ball relaxation, 100 relaxation steps and $\beta = 0.05$ unless
stated. TanPC is run three times with independent data, chip and initialisation; \dpc and the twin are run three
times with independent data and chip from a shared initialisation; Table~\ref{tab:analog-full} gives the mean and the
standard deviation. Every phase runs on the simulated chip: the free phase, the relaxation and the readout of the
update. We report the validation perplexity of the network as it exists on the chip, and the cosine between each update
and the backpropagation gradient of the loss of that network with respect to the stored weights. Unlike
\citet{jeong2026circuit}, whose twin is a circuit-matched backpropagation model with non-negative branches, our twin is
the ideal network. Our PAT uses the ideal network for its backward pass, $\mathbf{g}_x = \mathbf{W}^\top \mathbf{g}_y$
and $\mathbf{g}_W = \mathbf{g}_y \mathbf{x}^\top$ evaluated at the inputs that the chip actually produces, whereas
\citet{wright2022deep} fit a digital model of the devices; it is a lower bound on theirs. The cosines of PAT
are 0.986, 0.946, 0.888 and 0.763 under static mismatch, 0.963 and 0.783 with two branches, 0.895, 0.515 and 0.275
under saturation, 0.887 with two-bit weights, 0.426, 0.342, 0.455 and 0.378 in the combined regime, and 0.999, 0.994,
0.970 and 0.378 under weight noise.

\paragraph{Static mismatch.} For every weight of the attention and MLP matrices (embeddings and head excluded) we draw
once $m = 1 + \sigma \xi$, $\xi \sim \mathcal{N}(0, 1)$, clipped at $m \geq 0.01$, with $\sigma \in \{0.1, 0.2, 0.3,
0.5\}$, the range of \citet{jeong2026circuit}. The chip computes with $W \odot m$; the learner stores and updates $W$. Jeong
et al.\ draw $m$ for each non-negative branch, we draw it on the signed weight.

\paragraph{Two branches.} A conductance cannot be negative, so a signed weight is built from two devices,
$W = W^+ - W^-$, and the circuit subtracts the two currents. We set $W^+ = \max(W, 0) + c$ and $W^- = \max(-W, 0) + c$,
where the common-mode conductance $c = \operatorname{mean}\lvert W \rvert$ of the matrix stands in for the baseline that
both devices of a pair carry, and give each branch an independent static mismatch: $W_{\text{chip}} = W^+ m^+ - W^-
m^-$, with $\sigma \in \{0.1, 0.3\}$. The error then scales with $W^+ + W^-$ rather than $\lvert W \rvert$. Jeong et
al.\ train the two branches independently with a non-negativity projection; we derive them from $W$.

\paragraph{Saturation.} A device's current is proportional to voltage times conductance only for small signals, so each
synapse is a bounded nonlinear function applied before the summation on the wire: the prediction becomes $\hat{x}_i =
\sum_j \varphi(x_j W_{ij})$ instead of $\sum_j x_j W_{ij}$. In the two MLP matrices of every block we use $\varphi(u) =
\varphi_{\max} \tanh(u / \varphi_{\max})$, with attention left ideal, and set $\varphi_{\max}$ per matrix at
initialisation so that 1\%, 10\% or 26\% of the products exceed it, the levels of Jeong et al. Their activities are
non-negative and their $\varphi$ is one-quadrant, in every layer; ours are signed, so $\varphi$ is four-quadrant and
applied to the MLPs only.

\paragraph{Weight bits.} Each branch is rounded to $N \in \{2, 3, 4\}$ bits, with uniform levels between 0 and the
largest $\lvert W \rvert$ of the matrix, and the chip computes with the rounded weights throughout learning. Since a
single update is usually smaller than one level, a full-precision copy of the weights accumulates the updates, and the
rounding is treated as the identity when computing them (straight-through estimator), as in Jeong et al.; the cosine of
1.000 is measured against backpropagation with the same estimator. This baseline rounds the weights of the TanPC network
trained at full precision after training, with no further learning. At 8 and 16 bits all methods match the ideal chip.

\paragraph{Combined regime.} Moderate (10\%) saturation, $N \in \{3, 4\}$ bits during learning and static mismatch
$\sigma \in \{0.3, 0.5\}$ together, the recipe of Jeong et al., who sweep 2 to 16 bits and $\sigma \in [0, 0.5]$. The
costs are superadditive: the excess over the sum of the individual costs grows from 1.3 perplexity (4 bits,
$\sigma = 0.3$) to 6.2 (3 bits, $\sigma = 0.5$), and saturation contributes most of the total.

\paragraph{Weight noise.} At every use of the network (the free phase, each relaxation step, the readout and the
validation), each weight is multiplied by a fresh factor $n = 1 + \sigma_d \zeta$, $\zeta \sim \mathcal{N}(0, 1)$,
clipped at $n \geq 0$, with $\sigma_d \in \{1, 2, 5\}\%$, the range of Jeong et al., and, for TanPC, $\beta \in \{0.05, 0.5, 5\}$;
we also test $\sigma_d = 5\%$ inside the combined regime (4 bits, $\sigma = 0.5$). The results do not depend on
$\beta$. Both forms compute their errors as a Jacobian-vector product with the displacement,
\eqref{eq:tan-errors} and \eqref{eq:live-errors}, with the weights of each step, so the noise multiplies the
displacement. The twin,
trained without noise, loses only 0.3 perplexity under it, so noise harms the learning signal more than the deployed
network, and TanPC pays about 0.5 perplexity more than the twin for learning through it. Jeong et al.\ sweep
$\sigma_d$ only inside their combined regime, where incremental PC tolerates up to 5\%; its clamped output keeps the
errors of order one, so the noise is a small fraction of them.

\FloatBarrier
\section{Formal statements and proofs}
\label{app:formal}

This appendix gives the precise versions of the statements of Section~\ref{sec:methods}, together with their proofs.

\subsection{Setting}
\label{app:setting}

We write the network as a directed acyclic graph whose free vertices $1,\dots,L$ are numbered in
topological order, with the input vertex $0$ clamped, $\mathbf{x}_0 = \mathbf{u}$, and the output vertex
$\mathcal{O} = \{L\}$ the only vertex read by the cost. Each vertex has a prediction
$\hat{\mathbf{x}}_i = \sum_{j \in \mathrm{pa}(i)} g_{j,i}(\mathbf{x}_j)$ from its parents $\mathrm{pa}(i)$, with
$\theta_i$ the parameters of the maps into $i$, an error $\boldsymbol{\varepsilon}_i = \mathbf{x}_i - \hat{\mathbf{x}}_i$
and a precision $\boldsymbol{\Pi}_i \succ 0$, and
$E = \sum_i \tfrac12 \boldsymbol{\varepsilon}_i^{\top} \boldsymbol{\Pi}_i \boldsymbol{\varepsilon}_i$; we drop the
arguments $\theta$ and $\mathbf{y}$ of $E$ and $F_\beta$ when they are held fixed. At the free equilibrium
$\mathbf{x}^{*}$ we write $\mathbf{J}_{ij} = \mathbf{J}_{g_{j,i}}(\mathbf{x}^{*}_j) = \partial \hat{\mathbf{x}}_i / \partial \mathbf{x}_j$
for $j \in \mathrm{pa}(i)$, $j \geq 1$. The additive form of $\hat{\mathbf{x}}_i$ is not needed: for a prediction that
depends jointly on its parents, $\hat{\mathbf{x}}_i = g_i(\mathbf{x}_{\mathrm{pa}(i)})$, all the results below hold with
$\mathbf{J}_{ij} = \partial \hat{\mathbf{x}}_i / \partial \mathbf{x}_j$. We collect these blocks in the strictly block-lower-triangular matrix $\mathbf{J}$,
and set $\mathbf{D} = \mathbf{I} - \mathbf{J}$, $\boldsymbol{\Pi} = \mathrm{diag}(\boldsymbol{\Pi}_i)$ and
$\mathbf{H} = \mathbf{D}^{\top} \boldsymbol{\Pi} \mathbf{D}$; we write $\nabla_{\mathbf{x}} C$ for the gradient of
$C(\mathbf{x}_{\mathcal{O}}, \mathbf{y})$ at $\mathbf{x}^{*}$, which is non-zero only on the output block. Since
$\mathbf{J}$ is strictly block-lower-triangular, $\mathbf{D}$ is unit block-lower-triangular, hence invertible, with
$\mathbf{D}^{-1} = \sum_{m=0}^{L-1} \mathbf{J}^{m}$. The block $(\mathbf{D}^{-1})_{ij}$ is the sum over all paths from
$j$ to $i$ of the products of the Jacobians along the path, that is, the total derivative
$\partial \mathbf{x}_i / \partial \mathbf{x}_j$ of the forward pass with respect to a perturbation added at vertex $j$.

\subsection{The tangent model and the small-nudge limit}
\label{app:tangent}

\paragraph{Expansion of the nudged energy.} Let $\mathbf{x} = \mathbf{x}^{*} + \Delta\mathbf{x}$. Since the maps
$g_{j,i}$ are twice differentiable,
$\boldsymbol{\varepsilon}(\mathbf{x}^{*} + \Delta\mathbf{x}) = \mathbf{D}\, \Delta\mathbf{x} - \boldsymbol{\nu}(\Delta\mathbf{x})$
with $\boldsymbol{\nu}(\Delta\mathbf{x}) = \hat{\mathbf{x}}(\mathbf{x}^{*} + \Delta\mathbf{x}) - \hat{\mathbf{x}}(\mathbf{x}^{*}) - \mathbf{J}\, \Delta\mathbf{x} = O(\|\Delta\mathbf{x}\|^{2})$,
where we used $\boldsymbol{\varepsilon}(\mathbf{x}^{*}) = 0$. Expanding the cost around $\mathbf{x}^{*}_{\mathcal{O}}$ in
the same way gives
\begin{equation}
  F_\beta(\mathbf{x}^{*} + \Delta\mathbf{x}) \;=\; \beta\, C(\mathbf{x}^{*}_{\mathcal{O}}, \mathbf{y})
  \;+\; \underbrace{\tfrac12\, \Delta\mathbf{x}^{\top} \mathbf{H}\, \Delta\mathbf{x} + \beta\, \nabla_{\mathbf{x}} C^{\top} \Delta\mathbf{x}}_{Q_\beta(\Delta\mathbf{x})}
  \;+\; \underbrace{O(\|\Delta\mathbf{x}\|^{3}) + O(\beta \|\Delta\mathbf{x}\|^{2})}_{\mathcal{R}(\Delta\mathbf{x},\beta)} ,
  \label{eq:taylor}
\end{equation}
where the first remainder collects the cross term
$-\Delta\mathbf{x}^{\top} \mathbf{D}^{\top} \boldsymbol{\Pi}\, \boldsymbol{\nu}(\Delta\mathbf{x})$ and the higher-order
terms of $E$, and the second collects the curvature of $C$. The tangent model \eqref{eq:quadratic} keeps $Q_\beta$
and drops $\mathcal{R}$.

\begin{proposition}[Small-nudge limit]
\label{prop:small-nudge}
Let $F_\beta$ be three times continuously differentiable in $\mathbf{x}$ near $\mathbf{x}^{*}$. For $|\beta|$ small
enough, the nudged energy has a unique stationary point $\mathbf{x}^{*} + \Delta\mathbf{x}(\beta)$ near $\mathbf{x}^{*}$,
the map $\beta \mapsto \Delta\mathbf{x}(\beta)$ is twice continuously differentiable, and
\begin{equation}
  \Delta\mathbf{x}(\beta) \;=\; \Delta\bar{\mathbf{x}} + O(\beta^{2}), \qquad
  \Delta\bar{\mathbf{x}} = -\beta\, \mathbf{H}^{-1} \nabla_{\mathbf{x}} C ,
\end{equation}
where $\Delta\bar{\mathbf{x}}$ is the minimiser of $Q_\beta$, i.e.\ the solution of \eqref{eq:linear-system}.
\end{proposition}

\begin{proof}
Let $\boldsymbol{\Gamma}(\Delta\mathbf{x}, \beta) = \nabla_{\Delta\mathbf{x}} F_\beta(\mathbf{x}^{*} + \Delta\mathbf{x})$.
Since all errors vanish at $\mathbf{x}^{*}$,
$\nabla_{\mathbf{x}} E(\mathbf{x}^{*}) = \mathbf{D}^{\top} \boldsymbol{\Pi}\, \boldsymbol{\varepsilon}(\mathbf{x}^{*}) = 0$,
so $\boldsymbol{\Gamma}(0, 0) = 0$; and in the Hessian $\nabla^{2}_{\mathbf{x}} E(\mathbf{x}^{*})$ every term containing a
second derivative of the maps $g_{j,i}$ is multiplied by an error, so $\partial_{\Delta\mathbf{x}} \boldsymbol{\Gamma}(0, 0) = \mathbf{H}$,
which is positive definite because $\mathbf{D}$ is invertible and $\boldsymbol{\Pi} \succ 0$. The implicit function
theorem gives a unique $C^{2}$ branch $\Delta\mathbf{x}(\beta)$ with $\Delta\mathbf{x}(0) = 0$ and
$\Delta\mathbf{x}'(0) = -\mathbf{H}^{-1} \partial_\beta \boldsymbol{\Gamma}(0, 0) = -\mathbf{H}^{-1} \nabla_{\mathbf{x}} C$.
A Taylor expansion of order two concludes.
\end{proof}

\begin{lemma}[Formal version of Observation~\ref{obs:precisions}]
\label{lem:adjoint}
Let $\bar{\boldsymbol{\varepsilon}} = \mathbf{D}\, \Delta\bar{\mathbf{x}}$ be the errors of the tangent model at its
minimiser. Then, for any precisions,
\begin{equation}
  \boldsymbol{\Pi}_i\, \bar{\boldsymbol{\varepsilon}}_i = -\beta\, \boldsymbol{\delta}_i , \qquad
  \boldsymbol{\delta}_i = \Big( \frac{\partial \mathbf{x}_{\mathcal{O}}}{\partial \mathbf{x}_i} \Big)^{\!\top} \nabla_{\mathbf{x}_{\mathcal{O}}} C ,
\end{equation}
and the weight update of the tangent model, which we call its readout,
\begin{equation}
  G_{\mathrm{tan}} \;\coloneqq\; \frac{1}{\beta}\, \frac{\mathrm{d}}{\mathrm{d}t} \frac{\partial E}{\partial \theta}(\theta, \mathbf{x}^{*} + t\, \Delta\bar{\mathbf{x}}) \Big|_{t=0} ,
  \label{eq:tangent-readout}
\end{equation}
equals the backpropagation gradient $\nabla_\theta \mathcal{L}(\theta) = \nabla_\theta C(\mathbf{x}^{*}_{\mathcal{O}}(\theta), \mathbf{y})$
exactly, for every $\beta \neq 0$.
\end{lemma}

\begin{proof}
By \eqref{eq:linear-system}, $\mathbf{D}^{\top} (\boldsymbol{\Pi} \mathbf{D}\, \Delta\bar{\mathbf{x}}) = -\beta \nabla_{\mathbf{x}} C$,
hence $\boldsymbol{\Pi} \bar{\boldsymbol{\varepsilon}} = -\beta \mathbf{D}^{-\top} \nabla_{\mathbf{x}} C$; $\mathbf{D}$ is
invertible because, with the vertices ordered from input to output, $\mathbf{J}$ is strictly block-lower-triangular.
The vector $\boldsymbol{\delta} = \mathbf{D}^{-\top} \nabla_{\mathbf{x}} C$ solves
$\mathbf{D}^{\top} \boldsymbol{\delta} = \nabla_{\mathbf{x}} C$, which row by row is the backpropagation recursion
$\boldsymbol{\delta}_i = \nabla_{\mathbf{x}_i} C + \sum_k \mathbf{J}_{ki}^{\top} \boldsymbol{\delta}_k$ over the
vertices $k$ that vertex $i$ feeds into. Since
$\nabla_{\mathbf{x}} C$ is non-zero only on the output block,
$(\mathbf{D}^{-\top} \nabla_{\mathbf{x}} C)_i = ((\mathbf{D}^{-1})_{Li})^{\top} \nabla_{\mathbf{x}_{\mathcal{O}}} C = \boldsymbol{\delta}_i$.
For the readout,
$\nabla_{\theta_i} E = -(\partial \hat{\mathbf{x}}_i / \partial \theta_i)^{\top} \boldsymbol{\Pi}_i \boldsymbol{\varepsilon}_i$.
Differentiating along $\Delta\bar{\mathbf{x}}$ at $\mathbf{x}^{*}$, the term that differentiates
$\partial \hat{\mathbf{x}}_i / \partial \theta_i$ is multiplied by $\boldsymbol{\varepsilon}_i(\mathbf{x}^{*}) = 0$, and
the remaining term is
$-(\partial \hat{\mathbf{x}}_i / \partial \theta_i)^{\top} \boldsymbol{\Pi}_i \bar{\boldsymbol{\varepsilon}}_i
= \beta\, (\partial \hat{\mathbf{x}}_i / \partial \theta_i)^{\top} \boldsymbol{\delta}_i$. Dividing by $\beta$ gives
$\sum_i (\partial \hat{\mathbf{x}}_i / \partial \theta_i)^{\top} \boldsymbol{\delta}_i$, which is the chain rule for
$\nabla_\theta \mathcal{L}(\theta)$. Since $\Delta\bar{\mathbf{x}}$ is linear in $\beta$, the result does not depend on
$\beta$.
\end{proof}

\paragraph{The EP contrast.} With the exact nudged states, let
$\psi(\beta) = \nabla_\theta E(\mathbf{x}^{*} + \Delta\mathbf{x}(\beta))$. Then $\psi(0) = 0$ and
$\psi'(0) = \partial_{\mathbf{x}} \nabla_\theta E(\mathbf{x}^{*})\,[\Delta\mathbf{x}'(0)]$. By
Proposition~\ref{prop:small-nudge}, $\Delta\mathbf{x}'(0) = \Delta\bar{\mathbf{x}} / \beta$, so the computation in the
proof of Lemma~\ref{lem:adjoint} gives $\psi'(0) = \nabla_\theta \mathcal{L}$. The one-sided contrast $\psi(\beta)/\beta$ equals $\nabla_\theta \mathcal{L} + O(\beta)$, and, if $F_\beta$ is four times continuously differentiable jointly in $(\mathbf{x}, \theta)$, so that $\psi$
is $C^{3}$, the centred contrast $(\psi(\beta) - \psi(-\beta))/(2\beta)$ equals $\nabla_\theta \mathcal{L} + O(\beta^{2})$,
the even-order terms cancelling. The tangent readout \eqref{eq:tangent-readout} has no such bias, because it differentiates the quadratic
model, in which the remainder $\mathcal{R}$ of \eqref{eq:taylor} is absent.

\paragraph{Cost of a relaxation step.} The gradient of $Q_\beta$ is
$\mathbf{D}^{\top} \boldsymbol{\Pi} \mathbf{D}\, \Delta\mathbf{x} + \beta \nabla_{\mathbf{x}} C$. Computing
$\mathbf{D}\, \Delta\mathbf{x} = \Delta\mathbf{x} - \mathbf{J}\, \Delta\mathbf{x}$ takes one Jacobian-vector product per
edge, and applying $\mathbf{D}^{\top} = \mathbf{I} - \mathbf{J}^{\top}$ to $\boldsymbol{\Pi} \mathbf{D}\, \Delta\mathbf{x}$
takes one vector-Jacobian product per edge. Both are local to the edge, as are the messages of the non-linear
relaxation, which instead evaluates every prediction $\hat{\mathbf{x}}_i$ at the current state and then applies one
vector-Jacobian product per edge. The Jacobians of the tangent model are those of the free equilibrium, so they can be
computed once per training step and reused at every relaxation step.

\subsection{Conditioning of the nudged phase}
\label{app:conditioning}

We use the notation of Appendix~\ref{app:setting}. For block matrices we write $\|\mathbf{M}\|$ for the spectral norm,
and use the following fact: if $\|\mathbf{M}_{ij}\| \leq N_{ij}$ for every block, with $\mathbf{N}$ a non-negative
matrix, then $\|\mathbf{M}\| \leq \|\mathbf{N}\|$. Indeed, for $\mathbf{w} = (\mathbf{w}_j)$ and
$\xi_j = \|\mathbf{w}_j\|$, $\|\mathbf{M} \mathbf{w}\|^{2} = \sum_i \|\sum_j \mathbf{M}_{ij} \mathbf{w}_j\|^{2}
\leq \sum_i (\sum_j N_{ij} \xi_j)^{2} = \|\mathbf{N} \boldsymbol{\xi}\|^{2}$ and
$\|\boldsymbol{\xi}\| = \|\mathbf{w}\|$. We also use the Schur bound
$\|\mathbf{N}\| \leq \sqrt{\|\mathbf{N}\|_{1} \|\mathbf{N}\|_{\infty}}$, where $\|\mathbf{N}\|_{1}$ and
$\|\mathbf{N}\|_{\infty}$ are the largest column and row sums.

\begin{lemma}[Conditioning with uniform precisions]
\label{lem:spectral-bounds}
Let $\boldsymbol{\Pi}_i = \pi \mathbf{I}$ for every $i$. Then
\begin{equation}
  \lambda_{\max}(\mathbf{H}) \geq \pi, \qquad
  \lambda_{\min}(\mathbf{H}) \leq \pi \Big/ \max_{i > j} \Big\| \frac{\partial \mathbf{x}_i}{\partial \mathbf{x}_j} \Big\|^{2}, \qquad
  \kappa(\mathbf{H}) \geq \max_{i > j} \Big\| \frac{\partial \mathbf{x}_i}{\partial \mathbf{x}_j} \Big\|^{2} .
\end{equation}
\end{lemma}

\begin{proof}
Here $\mathbf{H} = \pi \mathbf{D}^{\top} \mathbf{D}$, so $\lambda_{\max}(\mathbf{H}) = \pi \|\mathbf{D}\|^{2}$ and
$\lambda_{\min}(\mathbf{H}) = \pi / \|\mathbf{D}^{-1}\|^{2}$. The output vertex has no children, so the last block column
of $\mathbf{J}$ vanishes and $\mathbf{D} \mathbf{w} = \mathbf{w}$ for every $\mathbf{w}$ supported on the output block;
hence $\|\mathbf{D}\| \geq 1$. The norm of a matrix is at least the norm of any of its blocks, and
$(\mathbf{D}^{-1})_{ij} = \partial \mathbf{x}_i / \partial \mathbf{x}_j$, so
$\|\mathbf{D}^{-1}\| \geq \max_{i > j} \|\partial \mathbf{x}_i / \partial \mathbf{x}_j\|$. The bound on $\kappa$ is the
ratio of the first two.
\end{proof}

\begin{remark}[Sensitivities and gains]
\label{rem:sensitivities}
Lemma~\ref{lem:spectral-bounds} bounds $\kappa$ from below by the sensitivities, and the gains bound the sensitivities
from above: $\|\partial \mathbf{x}_i / \partial \mathbf{x}_j\|$ is at most the sum, over the paths from $j$ to $i$, of
the products of the gains $\|\mathbf{J}_{i'j'}\|$ along the path. Large gains therefore allow large sensitivities but do
not force them: when the Jacobians along a path are misaligned, their product can be much smaller than the product of
their norms. In the networks we train the sensitivities do grow, and the condition number with uniform precisions
exceeds $10^{5}$ on the 6-block transformer (Figure~\ref{fig:ablations}d). The exponential step count of
Figure~\ref{fig:method}a is likewise the worst case, attained when the Jacobians align.
\end{remark}

\begin{proposition}[Formal version of Fix~\ref{fix:precisions}]
\label{prop:equilibration}
Let $\boldsymbol{\Pi}_i = \sigma_i^{-2} \mathbf{I}$ with scales $\sigma_i > 0$ that satisfy
\begin{equation}
  \sigma_i \;\geq\; \sum_{j \in \mathrm{pa}(i)} \|\mathbf{J}_{ij}\|\, \sigma_j
  \label{eq:scales-ineq}
\end{equation}
at every vertex, as the scales \eqref{eq:scales} do with equality, and let $c$ be the largest number of children of a
vertex. In the coordinates $\mathbf{v}_i = \Delta\mathbf{x}_i / \sigma_i$ the
Hessian of $Q_\beta$ is $\tilde{\mathbf{H}} = \tilde{\mathbf{D}}^{\top} \tilde{\mathbf{D}}$, with
$\tilde{\mathbf{D}} = \mathbf{I} - \tilde{\mathbf{J}}$ and $\tilde{\mathbf{J}}_{ij} = (\sigma_j / \sigma_i) \mathbf{J}_{ij}$, and
\begin{equation}
  \lambda_{\max}(\tilde{\mathbf{H}}) \leq (1 + \sqrt{c})^{2}, \qquad
  \lambda_{\min}(\tilde{\mathbf{H}}) \geq L^{-2}, \qquad
  \kappa(\tilde{\mathbf{H}}) \leq (1 + \sqrt{c})^{2} L^{2} ,
\end{equation}
The same holds for any common rescaling of the scales.
\end{proposition}

\begin{proof}
With $\Delta\mathbf{x} = \boldsymbol{\Sigma} \mathbf{v}$, $\boldsymbol{\Sigma} = \mathrm{diag}(\sigma_i \mathbf{I})$ and
$\boldsymbol{\Pi} = \boldsymbol{\Sigma}^{-2}$, the quadratic term of $Q_\beta$ is
$\tfrac12 \|\boldsymbol{\Sigma}^{-1} \mathbf{D} \boldsymbol{\Sigma} \mathbf{v}\|^{2}$, and
$\boldsymbol{\Sigma}^{-1} \mathbf{D} \boldsymbol{\Sigma} = \mathbf{I} - \tilde{\mathbf{J}}$, which gives
$\tilde{\mathbf{H}}$. A common factor in the scales cancels in $\sigma_j / \sigma_i$, which proves the last claim.

\emph{Upper bound.} Let $\tilde\omega_{ij} = \sigma_j \|\mathbf{J}_{ij}\| / \sigma_i$, so that
$\|\tilde{\mathbf{J}}_{ij}\| = \tilde\omega_{ij}$. By \eqref{eq:scales-ineq}, $\sum_{j} \tilde\omega_{ij} \leq 1$ for every
$i$, so every $\tilde\omega_{ij} \leq 1$, every row of
$\tilde{\boldsymbol{\Omega}} = (\tilde\omega_{ij})$ sums to at most one, and every column, having at most $c$ entries,
sums to at most $c$. By the two facts above,
$\|\tilde{\mathbf{J}}\| \leq \|\tilde{\boldsymbol{\Omega}}\| \leq \sqrt{c}$, hence
$\|\tilde{\mathbf{D}}\| \leq 1 + \sqrt{c}$ and
$\lambda_{\max}(\tilde{\mathbf{H}}) = \|\tilde{\mathbf{D}}\|^{2} \leq (1 + \sqrt{c})^{2}$.

\emph{Lower bound.} $\tilde{\mathbf{D}}^{-1} = \sum_{m=0}^{L-1} \tilde{\mathbf{J}}^{m}$, so the block
$(\tilde{\mathbf{D}}^{-1})_{ij}$ is the sum over paths from $j$ to $i$ of products of rescaled Jacobians, and its norm is
at most
$N_{ij} = \sum_{\text{paths } j \to i} \prod_{\text{edges } (j' \to i')} \tilde\omega_{i'j'} = (\sigma_j / \sigma_i)\, P_{j \to i}$,
where $P_{j \to i}$ is the sum over paths of the products of $\|\mathbf{J}_{i'j'}\|$ (the ratios telescope along a
path), with $P_{j \to j} = 1$ and $P_{j \to i} = 0$ if there is no path. Then $\sigma_j P_{j \to i} \leq \sigma_i$, by
induction on $i$ in topological order: for $i \neq j$, by \eqref{eq:scales-ineq},
$\sigma_j P_{j \to i} = \sum_{k \in \mathrm{pa}(i)} \|\mathbf{J}_{ik}\|\, \sigma_j P_{j \to k}
\leq \sum_{k \in \mathrm{pa}(i)} \|\mathbf{J}_{ik}\|\, \sigma_k \leq \sigma_i$, i.e.\ $N_{ij} \leq 1$. $\mathbf{N}$ is an
$L \times L$ lower-triangular matrix with entries at most one, so its row and column sums are at most $L$, and
$\|\tilde{\mathbf{D}}^{-1}\| \leq \|\mathbf{N}\| \leq L$. Hence
$\lambda_{\min}(\tilde{\mathbf{H}}) = \|\tilde{\mathbf{D}}^{-1}\|^{-2} \geq L^{-2}$.
\end{proof}

\begin{remark}
The upper bound uses only that each row of $\tilde{\boldsymbol{\Omega}}$ sums to at most one, and the lower bound only
that the path sums are dominated by the scales; both follow from \eqref{eq:scales-ineq}, not from the weights. The
inequality covers the floor at $10^{-6}$ on the gains of the reference model (Appendix~\ref{app:reference}), which only
enlarges the scales, and the division by $\sigma_L$. It requires the gains not to be underestimated, whereas Lanczos and
power iteration approach them from below (Appendix~\ref{app:equilibration-dag}). For a chain ($p = c = 1$), the lower bound is attained up to a constant when every edge has unit gain, since
$\tilde{\mathbf{D}}$ is then the bidiagonal difference matrix, whose smallest singular value is of order $1/L$.
\end{remark}

\begin{remark}[Per-edge cap]
\label{rem:cap}
On Qwen3-0.6B and the ViT the scales are set so that each rescaled edge has gain at most $\rho = 0.6$
(Appendices~\ref{app:qwen} and~\ref{app:vit}). This bounds each $\tilde\omega_{ij}$ rather than each row sum: the stream
after the MLP has two parents, so its row can sum to $2\rho > 1$ and \eqref{eq:scales-ineq} can fail there. Both bounds
still hold in a modified form as long as the cap on the range of the scales does not bind. With $p$ the largest number
of parents of a vertex, every row of $\tilde{\boldsymbol{\Omega}}$ sums to at most $p\rho$ and every column to at most
$c\rho$, so, as in the proof above, $\|\tilde{\mathbf{J}}\| \leq \rho\sqrt{pc}$ and
$\lambda_{\max}(\tilde{\mathbf{H}}) \leq (1 + \rho\sqrt{pc})^{2}$; in a transformer block $p = c = 2$, which gives
$(1 + 2\rho)^{2} = 4.84$, again independent of the weights. The top of the band is set from the tighter
$\hat\lambda_{\max}$, computed at every step from the norms of the blocks. For the lower bound, within a block,
the paths from the stream after attention to the stream after the MLP have rescaled gain at most $\rho + \rho^{2} < 1$,
and every other edge at most $\rho$, so every path sum $N_{ij}$ is at most one, and
$\lambda_{\min}(\tilde{\mathbf{H}}) \geq L^{-2}$ as above. The diagonal preconditioner of Tables~\ref{tab:qwen-hparams}
and~\ref{tab:vit-hparams} divides the step of vertex $i$ by $D_i \in [1,\, 1 + c\rho^{2}]$, so it can only lower
$\lambda_{\max}$, and lowers $\lambda_{\min}$ by at most a factor $1 + c\rho^{2} = 1.72$.

These bounds assume exact gains; with the Lanczos estimates they hold up to the accuracy of the estimates, for which
the cap $\rho = 0.6$ leaves a margin. On Qwen3-0.6B the cap on the range of the scales binds in the second half of both
runs (Appendix~\ref{app:qwen}), and then reduces the contraction of every edge: each rescaled gain is still at most
one, so $\lambda_{\max}(\tilde{\mathbf{H}}) \leq (1 + \sqrt{pc})^{2} = 9$, but the lower bound on
$\lambda_{\min}$ is no longer guaranteed, and convergence there is observed rather than proven. Over that part of the runs,
$\hat\lambda_{\max}$ stays at 1.72--1.73, the mean number of relaxation steps moves from 84--87 to 85--92, and the
cosine with the backpropagation gradient stays above 0.99999.
\end{remark}

\subsection{Local computation of the precisions}
\label{app:equilibration-dag}

The scales \eqref{eq:scales} are computed at the free equilibrium, before the nudged phase, with messages along the
edges of the network only.

\paragraph{(a) Edge gains.} The gain $\|\mathbf{J}_{ij}\|$ of an edge is the square root of the largest eigenvalue of
$\mathbf{J}_{ij}^{\top} \mathbf{J}_{ij}$, which we estimate with the Lanczos algorithm. Starting from a random unit
vector $\mathbf{w}_1$, each iteration applies $\mathbf{J}_{ij}^{\top} \mathbf{J}_{ij}$ to the current vector
$\mathbf{w}_k$ and orthogonalises the result against $\mathbf{w}_k$ and $\mathbf{w}_{k-1}$, which gives the next vector
$\mathbf{w}_{k+1}$ and the entries of a tridiagonal matrix $\mathbf{T}_k$. The estimate $\|\mathbf{J}_{ij}\|^{2}$ is the
largest eigenvalue of $\mathbf{T}_k$; on Qwen3-0.6B and on the ViT we use $k = 6$ iterations. Each iteration is one Jacobian-vector and one
vector-Jacobian product through the map of that edge, the same operations as a step of the tangent relaxation
(Appendix~\ref{app:tangent}). Power iteration, $\mathbf{w} \leftarrow \mathbf{J}_{ij}^{\top} \mathbf{J}_{ij} \mathbf{w}
/ \|\mathbf{J}_{ij}^{\top} \mathbf{J}_{ij} \mathbf{w}\|$, uses the same products, but Lanczos converges faster for the
same number of iterations; on the reference model, which is small, we use 10 iterations of power iteration. The eigenvalues of the $6 \times 6$ matrix $\mathbf{T}_6$ cost nothing in comparison. Like
power iteration, Lanczos approaches the gain from below; on Qwen3-0.6B and the ViT the cap of $0.6$ on every rescaled
gain leaves a margin for this underestimate, and on the reference model the upper edge of the band lies above the bound
of Proposition~\ref{prop:equilibration}. The cost of this step on Qwen3-0.6B is given in Appendix~\ref{app:cost}.

\paragraph{(b) Scale propagation.} The scales are then computed in one sweep in topological order: each vertex receives
the messages $\|\mathbf{J}_{ij}\| \sigma_j$ from its parents, sums them, and sends $\|\mathbf{J}_{ki}\| \sigma_i$ to each
child $k$, starting from $\sigma_0 = 1$ at the input. This is the same message pattern as the forward pass. The
normalisation $\sigma_L = 1$ of the main text divides every scale by $\sigma_L$, which requires broadcasting one number;
by Proposition~\ref{prop:equilibration} it does not change the spectrum of the rescaled problem.

\subsection{Convergence rates}
\label{app:rates}

This section derives the number of relaxation steps for gradient descent (Section~\ref{sec:pcn})
and for heavy ball, \eqref{eq:ticks-heavy-ball} (Fix~\ref{fix:heavy-ball}). Relaxation on the quadratic
$Q_\beta$ is a linear iteration, so its error $\chi_t$ to the minimiser can be analysed in
the eigenbasis of the Hessian ($\tilde{\mathbf{H}}$ in rescaled coordinates), where each eigenvalue
$\lambda \in [\lambda_{\min}, \lambda_{\max}]$ gives a scalar recurrence.

\paragraph{Gradient descent.} With step $\alpha = 1/\lambda_{\max}$, $\chi_{t+1} = (1 - \alpha \lambda) \chi_t$, and the
slowest factor is $1 - \lambda_{\min}/\lambda_{\max} = 1 - 1/\kappa$. Reaching a relative accuracy $\tau$ takes
$T = \ln(1/\tau) / (-\ln(1 - 1/\kappa)) \approx \kappa \ln(1/\tau)$ steps, as stated in Section~\ref{sec:pcn}.

\paragraph{Heavy ball.} Eq.~\eqref{eq:polyak} gives $\chi_{t+1} = (1 + \mu - \alpha\lambda) \chi_t - \mu \chi_{t-1}$,
with characteristic polynomial $X^{2} - (1 + \mu - \alpha\lambda) X + \mu$. Let
$\Lambda_{+} = \sqrt{\lambda_{\max}}$ and $\Lambda_{-} = \sqrt{\lambda_{\min}}$, so that \eqref{eq:polyak} reads
$\alpha = 4/(\Lambda_{+} + \Lambda_{-})^{2}$ and $\sqrt{\mu} = (\Lambda_{+} - \Lambda_{-})/(\Lambda_{+} + \Lambda_{-})$.
Then
\begin{equation}
  1 + \mu - \alpha \lambda \;=\; \frac{2(\Lambda_{+}^{2} + \Lambda_{-}^{2}) - 4\lambda}{(\Lambda_{+} + \Lambda_{-})^{2}} ,
\end{equation}
which is linear in $\lambda$ and equals $2\sqrt{\mu}$ at $\lambda = \Lambda_{-}^{2}$ and $-2\sqrt{\mu}$ at
$\lambda = \Lambda_{+}^{2}$. Hence $|1 + \mu - \alpha\lambda| \leq 2\sqrt{\mu}$ on the whole band, the two roots are
complex conjugate (or double), and both have modulus $\sqrt{\mu}$. Every mode contracts at the rate
$\rho = \sqrt{\mu} = (\sqrt{\kappa} - 1)/(\sqrt{\kappa} + 1)$, up to a factor linear in $t$ at the two ends of the band
where the root is double. This factor can be bounded uniformly over the band. Write
$1 + \mu - \alpha\lambda = 2\rho \gamma$ with $\gamma \in [-1, 1]$ and $\chi_t = \rho^{t} y_t$; the recurrence becomes the
Chebyshev recurrence $y_{t+1} = 2\gamma\, y_t - y_{t-1}$, whose solution is
$y_t = y_0\, U_t(\gamma) - y_{-1}\, U_{t-1}(\gamma)$, with $U_t$ the Chebyshev polynomials of the second kind. The relaxation
starts at rest, $\chi_{-1} = \chi_0$, so $y_{-1} = \rho\, \chi_0$, and $|U_t(\gamma)| \leq t + 1$ on $[-1, 1]$; hence
$|\chi_t| \leq \rho^{t} (t + 1 + \rho\, t)\, |\chi_0| \leq (2t + 1)\, \rho^{t}\, |\chi_0|$ for every mode, double roots
included. The modes are orthogonal, so, with $\mathbf{v}_0 = \mathbf{v}_{-1} = 0$ and $\bar{\mathbf{v}}$ the minimiser,
\begin{equation}
  \|\mathbf{v}_t - \bar{\mathbf{v}}\| \;\leq\; (2t + 1)\, \rho^{t}\, \|\bar{\mathbf{v}}\| \qquad \text{for every } t \geq 0 .
  \label{eq:hb-strict}
\end{equation}
Since $-\ln \rho = \ln\frac{1 + 1/\sqrt{\kappa}}{1 - 1/\sqrt{\kappa}} \geq 2/\sqrt{\kappa}$, $\rho^{t} \leq e^{-2t/\sqrt{\kappa}}$,
and a relative accuracy $\tau$ in \eqref{eq:hb-strict} is guaranteed after any number of steps $T$ with
\begin{equation}
  T \;\geq\; \tfrac12 \sqrt{\kappa}\, \big[ \ln(1/\tau) + \ln(2T + 1) \big] ,
  \quad\text{that is,}\quad
  T \;=\; \tfrac12 \sqrt{\kappa}\, \ln(1/\tau) + O\big( \sqrt{\kappa}\, \ln(\sqrt{\kappa}\, \ln(1/\tau)) \big) .
\end{equation}
The leading term is \eqref{eq:ticks-heavy-ball}, and Proposition~\ref{prop:equilibration} bounds it by
$\tfrac{1+\sqrt{c}}{2} L \ln(1/\tau)$: the worst-case number of steps is linear in the depth, up to a logarithmic
factor.

\begin{remark}
\label{rem:band}
The constants need only a band $[\hat\lambda_{\min}, \hat\lambda_{\max}]$ that is used in place of the true extremes. A
mode of eigenvalue $\lambda$ is stable if and only if $\alpha\lambda < 2(1+\mu)$, that is,
$\lambda < \hat\lambda_{\min} + \hat\lambda_{\max}$, so the iteration is stable as long as
$\lambda_{\max} < \hat\lambda_{\min} + \hat\lambda_{\max}$, in particular whenever $\hat\lambda_{\max} \geq \lambda_{\max}$. If $\hat\lambda_{\min}$ is larger than some
eigenvalues, those modes are outside the band: the roots are real and below one, so they still converge, but more
slowly than $\rho$. A band tighter than the worst-case bounds of Proposition~\ref{prop:equilibration} is safe at
the top as long as $\lambda_{\max} < \hat\lambda_{\min} + \hat\lambda_{\max}$, and costs speed, not stability, at the bottom.
\end{remark}

\paragraph{\dpc.} TanPC relaxes a fixed quadratic, and the analysis above applies to it exactly. \dpc takes every
Jacobian at the live state, so its iteration changes as the state moves. In the rescaled coordinates, with
$\mathbf{x} = \mathbf{x}^{*} + \boldsymbol{\Sigma} \mathbf{v}$, it reads
\begin{equation}
  \mathbf{v}_{t+1} = \mathbf{v}_t + \mu (\mathbf{v}_t - \mathbf{v}_{t-1}) - \alpha\, \mathbf{g}_\beta(\mathbf{v}_t), \qquad
  \mathbf{g}_\beta(\mathbf{v}) = \tilde{\mathbf{D}}(\mathbf{v})^{\top} \tilde{\mathbf{D}}(\mathbf{v})\, \mathbf{v}
  + \beta\, \boldsymbol{\Sigma}\, \nabla_{\mathbf{x}} C(\mathbf{x}^{*} + \boldsymbol{\Sigma} \mathbf{v}) ,
  \label{eq:live-iteration}
\end{equation}
where $\tilde{\mathbf{D}}(\mathbf{v}) = \mathbf{I} - \tilde{\mathbf{J}}(\mathbf{v})$ is built from the rescaled Jacobians at
the live state, $\tilde{\mathbf{J}}_{ij}(\mathbf{v}) = (\sigma_j/\sigma_i)\, \mathbf{J}_{g_{j,i}}(\mathbf{x}^{*}_j + \sigma_j \mathbf{v}_j)$,
and $\mathbf{v}_0 = \mathbf{v}_{-1} = 0$. With the Jacobians frozen at $\mathbf{v} = 0$, \eqref{eq:live-iteration} is the
heavy-ball relaxation of TanPC.

\begin{proposition}[Convergence of \dpc for a small nudge]
\label{prop:live-convergence}
Let the maps $g_{j,i}$ and the cost have Lip\-schitz-continuous second derivatives near $\mathbf{x}^{*}$, and let $\alpha$
and $\mu$ be set by \eqref{eq:polyak} on a band for which the iteration matrix $\mathbf{M}_0$ of TanPC (below) has
spectral radius $\rho_0 < 1$, which Remark~\ref{rem:band} guarantees, with $\rho_0 = \sqrt{\mu}$ when the band contains
the spectrum of $\tilde{\mathbf{H}}$. For every
$\eta' \in (0, 1 - \rho_0)$ there is $\beta_0 > 0$ such that, for every nudge $|\beta| \leq \beta_0$, the iteration
\eqref{eq:live-iteration} converges from the free state to a fixed point $\hat{\mathbf{v}}(\beta)$, with
\begin{equation}
  \|\mathbf{v}_t - \hat{\mathbf{v}}(\beta)\| \;\leq\; c_{\eta'}\, (\rho_0 + \eta')^{t}\, \|\hat{\mathbf{v}}(\beta)\| ,
  \qquad \hat{\mathbf{v}}(\beta) = \bar{\mathbf{v}} + O(\beta^{2}),
\end{equation}
where $\bar{\mathbf{v}} = \boldsymbol{\Sigma}^{-1} \Delta\bar{\mathbf{x}}$ is the solution of TanPC and $c_{\eta'}$
depends on $\eta'$ and on $\mathbf{M}_0$, hence on the band and on the spectrum of $\tilde{\mathbf{H}}$, but not on
$\beta$.
\end{proposition}

\begin{proof}
\emph{Fixed point.} At $\beta = 0$, $\mathbf{g}_0(0) = 0$. In the derivative of $\mathbf{g}_\beta$ at $\mathbf{v} = 0$,
every term that differentiates a Jacobian is multiplied by $\mathbf{v}$ or by $\beta$, so
$\partial_{\mathbf{v}} \mathbf{g}_0(0) = \tilde{\mathbf{H}}$, which is invertible. As in
Proposition~\ref{prop:small-nudge}, the implicit function theorem gives, for a small nudge, a unique zero
$\hat{\mathbf{v}}(\beta)$ of $\mathbf{g}_\beta$ near the origin, with
$\hat{\mathbf{v}}'(0) = -\tilde{\mathbf{H}}^{-1} \boldsymbol{\Sigma} \nabla_{\mathbf{x}} C$; hence
$\hat{\mathbf{v}}(\beta) = \bar{\mathbf{v}} + O(\beta^{2})$ and $\|\hat{\mathbf{v}}(\beta)\| = O(\beta)$.

\emph{Linearisation.} Write $\mathbf{z} = (\mathbf{v}_t, \mathbf{v}_{t-1})$ and $\Phi_\beta$ for the map
$\mathbf{z} \mapsto (\mathbf{v}_{t+1}, \mathbf{v}_t)$ of \eqref{eq:live-iteration}. Its derivative is
\begin{equation}
  D\Phi_\beta(\mathbf{z}) = \begin{pmatrix} (1 + \mu)\mathbf{I} - \alpha\, \partial_{\mathbf{v}} \mathbf{g}_\beta(\mathbf{v}_t) & -\mu \mathbf{I} \\ \mathbf{I} & 0 \end{pmatrix} ,
\end{equation}
and $\mathbf{M}_0 = D\Phi_0(0)$ is the iteration matrix of TanPC. By the assumed smoothness, there are $r_0, K > 0$ such
that $\|\partial_{\mathbf{v}} \mathbf{g}_\beta(\mathbf{v}) - \tilde{\mathbf{H}}\| \leq K (|\beta| + \|\mathbf{v}\|)$ for
$\|\mathbf{v}\| \leq r_0$, hence $\|D\Phi_\beta(\mathbf{z}) - \mathbf{M}_0\| \leq \alpha K (|\beta| + \|\mathbf{z}\|)$.

\emph{Contraction.} Every eigenvalue of $\mathbf{M}_0$ has modulus at most $\rho_0$. For every $\eta' > 0$ there is
therefore a norm $\|\cdot\|_{\eta'}$ on the pairs $\mathbf{z}$ with
$\|\mathbf{z}\| \leq \|\mathbf{z}\|_{\eta'} \leq c_{\eta'} \|\mathbf{z}\|$, in which
$\|\mathbf{M}_0\|_{\eta'} \leq \rho_0 + \eta'/2$; the induced operator norms then satisfy
$\|\mathbf{A}\|_{\eta'} \leq c_{\eta'} \|\mathbf{A}\|$. Choose a radius $r \leq r_0$ and then $\beta_0$ so that
$c_{\eta'} \alpha K (\beta_0 + r) \leq \eta'/2$. On the ball $B = \{\|\mathbf{z}\|_{\eta'} \leq r\}$, which lies in
$\{\|\mathbf{z}\| \leq r_0\}$, $\Phi_\beta$ is then Lipschitz with constant $q = \rho_0 + \eta' < 1$ in
$\|\cdot\|_{\eta'}$, by the mean value inequality. Moreover
$\|\Phi_\beta(\mathbf{z})\|_{\eta'} \leq q \|\mathbf{z}\|_{\eta'} + \|\Phi_\beta(0)\|_{\eta'}$, and
$\Phi_\beta(0) = (-\alpha \beta \boldsymbol{\Sigma} \nabla_{\mathbf{x}} C(\mathbf{x}^{*}), 0)$ is of order $\beta$, so
$\Phi_\beta$ maps $B$ into itself once $\beta_0$ is also chosen so that $\|\Phi_\beta(0)\|_{\eta'} \leq (1 - q) r$. By the
contraction mapping theorem, $\Phi_\beta$ has a unique fixed point in $B$, which is
$(\hat{\mathbf{v}}(\beta), \hat{\mathbf{v}}(\beta))$, and the iterates started from the free state,
$\mathbf{z}_0 = 0 \in B$, converge to it at the rate $q$. Returning to the Euclidean norm costs the constant
$c_{\eta'}$.
\end{proof}

\begin{remark}
The threshold $\beta_0$ is not explicit, but the size of the perturbation is. By the mean value theorem, the motion of the
state changes the rescaled edge $j \to i$ by at most
$(\sigma_j/\sigma_i)\, \mathrm{Lip}_{ij}\, \sigma_j \|\mathbf{v}_j\| \leq (\mathrm{Lip}_{ij} / \|\mathbf{J}_{ij}\|)\, \|\Delta\mathbf{x}_j\|$,
where $\mathrm{Lip}_{ij}$ is the Lipschitz constant of the Jacobian of the edge and the inequality uses
$\sigma_j \|\mathbf{J}_{ij}\| \leq \sigma_i$, from \eqref{eq:scales}. This is the relative change of the Jacobian over the
displacement the edge actually sees, and it does not grow with the range of the scales. The perturbation must however
stay below the margin $1 - \rho_0$, which is $1 - \sqrt{\mu} \approx 2/\sqrt{\kappa}$ when the band contains the spectrum, of order $1/L$ by
Proposition~\ref{prop:equilibration}, and $c_{\eta'}$ grows near the ends of the band, where the roots of the heavy-ball
recurrence are double. A deeper network therefore needs a smaller nudge, which is consistent with the guarantee being
local: on Qwen3-0.6B, the gate dropped 14 of 1.95M sequences with \dpc, against 8 with TanPC
(Appendix~\ref{app:qwen}).
\end{remark}

\subsection{Dynamic range in single precision}
\label{app:dynamic-range}

This section gives an estimate, not a bound, that makes Observation~\ref{obs:fp32} quantitative. Let $\rho_{\mathrm{f}}$ be the unit roundoff of the format, $2^{-24} \approx 6 \cdot 10^{-8}$ in single precision and
$2^{-53} \approx 1.1 \cdot 10^{-16}$ in double precision. When the nudged state is stored as
$\mathbf{x}^{*}_i + \Delta\mathbf{x}_i$, rounding perturbs the displacement by $\boldsymbol{\zeta}_i$ with
$\|\boldsymbol{\zeta}_i\| \lesssim \rho_{\mathrm{f}} \|\mathbf{x}^{*}_i\|$ whenever
$\|\Delta\mathbf{x}_i\| \ll \|\mathbf{x}^{*}_i\|$. The error $\boldsymbol{\zeta}_i$ enters $\boldsymbol{\varepsilon}_i$
directly, so the precision-weighted error read out at vertex $i$ is perturbed by
$\boldsymbol{\Pi}_i \boldsymbol{\zeta}_i = \sigma_i^{-2} \boldsymbol{\zeta}_i$. By \eqref{eq:errors-are-adjoints}, the
signal is $\boldsymbol{\Pi}_i \bar{\boldsymbol{\varepsilon}}_i = -\beta \boldsymbol{\delta}_i$, and since
$\bar{\boldsymbol{\varepsilon}}_i = \sigma_i (\bar{\mathbf{v}}_i - \sum_j \tilde{\mathbf{J}}_{ij} \bar{\mathbf{v}}_j)$, it
has size $\|\bar{\mathbf{v}}\| / \sigma_i$ up to a factor of order one if $\bar{\mathbf{v}}$ is balanced, that is, if
$\sigma_i \|\boldsymbol{\delta}_i\|$ is comparable across vertices. What holds in general is the one-sided bound
$\sigma_i \|\boldsymbol{\delta}_i\| \leq \|\nabla_{\mathbf{x}} C\|$, since
$\|\partial \mathbf{x}_L / \partial \mathbf{x}_i\| \leq P_{i \to L} \leq \sigma_L / \sigma_i$ with $\sigma_L = 1$
(proof of Proposition~\ref{prop:equilibration}); the signal can therefore be smaller, and the estimate below then
underestimates the error. The relative error of the readout at vertex $i$ is therefore of order
\begin{equation}
  \mathrm{err}_i \;\approx\; \frac{\sigma_i^{-2} \rho_{\mathrm{f}} \|\mathbf{x}^{*}_i\|}{\|\bar{\mathbf{v}}\| / \sigma_i}
  \;=\; \rho_{\mathrm{f}} \frac{\|\mathbf{x}^{*}_i\|}{\sigma_i \|\bar{\mathbf{v}}\|}
  \;\approx\; \rho_{\mathrm{f}} \frac{\|\mathbf{x}^{*}_i\|}{\|\Delta\bar{\mathbf{x}}_i\|} ,
\end{equation}
the ratio between the resolution of the stored state and the displacement it has to carry. Since
$\bar{\mathbf{v}} = \beta \mathbf{v}^{(1)}$ with $\mathbf{v}^{(1)}$ independent of $\beta$, keeping every
$\mathrm{err}_i$ small requires
\begin{equation}
  \beta \;\gg\; \beta_{\min} \;=\; \rho_{\mathrm{f}} \max_i \frac{\|\mathbf{x}^{*}_i\|}{\sigma_i \|\mathbf{v}^{(1)}\|} ,
\end{equation}
which, with $\sigma_L = 1$, grows in proportion to $1 / \min_i \sigma_i$, the range of the scales. On the other hand, the
contrast of the non-linear relaxation has a relative bias of order $\beta^{2}$ (centred) or $\beta$ (one-sided)
(Appendix~\ref{app:tangent}), which requires $\beta \ll \beta_{\max}$, with $\beta_{\max}$ set by the curvature of the
energy and of the cost and independent of the format. A single $\beta$ serves every vertex only if
$\beta_{\min} \ll \beta_{\max}$. Each decade in the range of the scales raises $\beta_{\min}$ by a decade; double
precision moves $\beta_{\min}$ down by about nine decades with respect to single precision, which is why the window
closes far sooner in single precision.

\end{document}